\documentclass[pdflatex,sn-mathphys-ay]{sn-jnl}
\usepackage[T1]{fontenc}
\usepackage{tgtermes}
\usepackage{tgcursor}
\usepackage{amsmath,amssymb,amsfonts}
\usepackage{graphicx}
\usepackage{booktabs}
\usepackage{longtable}
\usepackage{array}
\usepackage{calc}
\usepackage{setspace}
\usepackage{url}
\usepackage[htt]{hyphenat}
\makeatletter\g@addto@macro\UrlBreaks{\do\/\do\_\do\.}\makeatother
\providecommand{\tightlist}{\setlength{\itemsep}{0pt}\setlength{\parskip}{0pt}}

\providecommand{\texorpdfstring}[2]{#1}
\begin{document}
\typeout{LWTEXTWIDTH=\the\textwidth}
\title[What a Clustering Quote Is Worth: A Floor and a Certificate]{What a Clustering Quote Is Worth: A Resolution Floor and a Sampling Certificate for Label-Free Selection}
\author*[1]{\fnm{Long} \sur{Zhang}}\email{zhanglong@ustc.edu}
\affil*[1]{\orgname{China Satellite Maritime Tracking and Control Department}, \orgaddress{\city{Jiangyin}, \postcode{214400}, \state{Jiangsu}, \country{China}}}
\abstract{Label-free selection asks which analysis to return for an unlabelled corpus. This paper prices an answer rather than a method: a selector commits to a partition, an adversary picks a ground from the same answer class, and the value is $1-R^{\ast}(\Pi_X)$, computable in $O(m^2)$ and degenerate exactly when a uniformly correct selector exists. The price rests on three results. A chance-corrected agreement is a Hamming statement read through three normalisers; when they do not coincide, the excess of the adjusted-Rand (ARI) maximin over the midpoint cap for one comparison in ARI coordinates is at most $3-2\sqrt2$, an algebraic identity at every finite $n$ rather than a scan. The constant $0.172$ is a one-sided rounded cover of that excess, not an ordering-preservation threshold: two readings differing by less than it are not guaranteed to be separated, and a larger difference may still be correction rather than signal. Thinning a ground set to $s$ of $m$ obeys an exact finite-sample law, so a price can be quoted with a quantile rather than an order; the resulting certificate is optimal among those reading only the marginals and, on 372 real rows, has a mean cover of $0.4091$ against a mean realised exceedance frequency of $0.2056$. Under a one-factor model, a shared variance component gives an effective library size $1/(2\rho)$ that enlargement cannot raise, where $\rho$ is a protocol property that no single library identifies. Three reporting rules follow, and a reproduction package regenerates every printed number.
}
\maketitle

\section*{0. What this paper claims}\label{what-this-paper-claims}

A corpus that carries no labels can be handed to any of several
analyses, and the question here is what a label-blind choice among them
is worth. The answer is a \textbf{value}: a one-shot zero-sum game in
which a selector commits to one answer and an adversary then picks a
ground from the same answer class, with value \(1-R^{\ast}(\Pi_X)\)
(Theorems 1 and 2). The construction is definitional: the impossibility
is the non-degeneracy of a number rather than a claim about the
difficulty of clustering. It defines the object whose price the rest of
the paper studies and is not put forward as the paper's main finding.

The paper makes three claims. The first is a \textbf{floor}: a
chance-corrected agreement is a Hamming statement read through three
normalisers, and when the three fail to coincide the excess of the ARI
maximin over the midpoint cap is at most \(3-2\sqrt2\) ARI points. That
constant is a supremum over a one-parameter family, approached by
integer cells and attained by none; the bound is an algebraic identity
at every finite \(n\), with exhaustive enumeration serving as a ladder
of checks (§3). What it bounds is one comparison read two ways: the same
answer against the same two grounds, once in the coordinates of the ARI
and once in the Rand coordinates the correction starts from. As a
one-sided reporting cover, \(0.172\) ARI points gives the range within
which this bound cannot separate two readings of one comparison; it does
not imply that the answers are ordered, and a larger difference may
still be correction rather than signal.

The second is a \textbf{certificate}: with the answers held fixed and
the grounds thinned to \(s\) of \(m\), the optimism of a quoted price
obeys an exact finite-sample law, with no model and no asymptotics, so a
quote can be printed with a quantile, not only with an order (§4.1). A
union bound over the answers turns the law into a certificate, and that
certificate is optimal among those reading the law through its marginals
alone (the Fréchet bound), so the gap between the printed cover and the
enumerated frequency, net of what the ceiling at one removes, measures
the dependence the marginals cannot see. The same certificate is run on
a panel of 372 real rows.

The third is a \textbf{second impossibility}: under a one-factor model,
a library whose answers share a variance component has an effective size
\(1/(2\rho)\) that enlargement cannot raise, so a protocol-homogeneous
library does not concentrate its ceiling however large it grows (§4.2);
\(\rho\) is a property of the protocol, not of the corpus, and one
library does not identify it. The count that does work is the ground set
rather than the library: §4.3 follows it in both directions, where a
residual falls and a price rises at rates determined by their own tails.

Two scope statements bound what a price can mean, and both are used
later. The premise is answer richness rather than ignorance: the ground
class contains every partition in the library's answer class, so the
library's own answers are admissible grounds, though it need not contain
every partition of \(X\). Where the ground is readable from \(X\) itself
and the induced ground is itself a library answer, the obstruction
dissolves (Theorem 18, §7); for externally generated grounds the paper
makes no claim. The price is a diagnostic rather than an invoice:
computing \(1-R^{\ast}\) requires knowing the ground class, and what the
theorems bound is what a label-blind selector can be worth, not what an
operator can charge without labels.

§5 reports what the panel measures and refuses, §6 repeats the argument
one level down at the choice of \(k\), §7 turns the same argument into
an instantiation recipe, §8 registers the status of every statement,
including the ones that are bookkeeping, and §9 shows that the
reproduction package regenerates every printed quantity and asserts the
registered values, while the renderings, derived columns and
structurally asserted values that are not registered one by one are
listed in the disclosure below. An applied reader can begin with the
five-step reporting workflow of §7.5 before turning to the proofs.

\section*{1. Setting and notation}\label{setting-and-notation}

Let \(X\) be a corpus, a finite set of \(n\) objects with no labels. A
\textbf{partition} \(\pi\) of \(X\) is a set of non-empty, pairwise
disjoint blocks whose union is \(X\); we write \(|\pi|\) for the number
of blocks. A \textbf{labelling} \(y\) is identified with the partition
it induces (two labellings that differ only by renaming classes are the
same object), so a labelling \(y\) of \(X\) is any partition of \(X\);
when \(y\) is used as a ground, it must lie in the declared ground
class, which below is the answer class \(\Pi_X\) (or the class
\(\mathcal{G}\) of §7). The identification removes class names, which
are unobservable anyway, and lets regret be a function of two
partitions.

\emph{Scope of the ground class.} Because the ground class is
\textbf{answer-rich}, containing every partition the library can produce
and not necessarily every partition of \(X\), it contains the selector's
own possible outputs. The self-reference is stated as a premise, and the
impossibility is relative to it. It does not assert that no selector is
uniformly correct when the ground comes from a process independent of
the library, and it is not Wolpert's no-free-lunch theorem over a
uniform average of objectives (§1.1); where the ground is external, the
result makes no claim either way.

Let \(\mathcal{P}\) be a finite library of clustering paradigms with at
least two members. For \(p\in\mathcal{P}\) and an integer \(k\ge2\),
\(D_p(X)\) is the distance or affinity that paradigm induces and
\(\mathrm{Cluster}(D_p(X),k)\) is the partition it returns at cluster
count \(k\), and

\[U_p(X,y) = \mathrm{ARI}\big(\mathrm{Cluster}(D_p(X),k),\,y\big)\]

is its utility under labelling \(y\), with \(\mathrm{ARI}\) the adjusted
Rand index (Steinley 2004). The \textbf{answer class} of the library on
\(X\) is

\[\Pi_X=\big\{\mathrm{Cluster}(D_p(X),k)\ :\ p\in\mathcal{P},\ 2\le k\le K\big\},\]

the set of partitions the library can be asked to produce, at whatever
cluster count. The oracle at a fixed \(k\) is
\(p^{\*}(X,y)=\arg\max_{p\in\mathcal{P}} U_p(X,y)\), and the
\textbf{regret} of returning \(p\) under \(y\) is \(1-U_p(X,y)\);
because the ARI admits negative values, this regret can exceed one, and
the price of a single answer can reach \(1.5\), at the three- and
four-point crossings of Corollary 1.

A \textbf{label-free selector} is any map \(\sigma:X\mapsto\mathcal{P}\)
that depends on \(X\) alone. A selector is \textbf{uniformly correct} if
for every corpus \(X\) and every ground \(y\) in the declared ground
class of \(X\), \(\sigma(X)\) is optimal for \(y\). The question of the
paper is whether such a selector exists, and what an answer costs when
it does not.

\subsection*{1.1 Where this impossibility
sits}\label{where-this-impossibility-sits}

The impossibility has an established literature; the entries in Table 1
are earlier results, not contributions of this paper. Table 1 separates
this statement from the classical ones.

Table 1. Where this impossibility sits: the object each axiom family
constrains, what it rules out, and the source of the statement.

{\setstretch{1.0}
\begin{table}[htbp]
\centering\scriptsize
\begin{tabular}{@{}
  >{\raggedright\arraybackslash}p{(\linewidth - 6\tabcolsep) * \real{0.2500}}
  >{\raggedright\arraybackslash}p{(\linewidth - 6\tabcolsep) * \real{0.2500}}
  >{\raggedright\arraybackslash}p{(\linewidth - 6\tabcolsep) * \real{0.2500}}
  >{\raggedright\arraybackslash}p{(\linewidth - 6\tabcolsep) * \real{0.2500}}@{}}
\toprule\noalign{}
\begin{minipage}[b]{\linewidth}\raggedright
family
\end{minipage} & \begin{minipage}[b]{\linewidth}\raggedright
the object it constrains
\end{minipage} & \begin{minipage}[b]{\linewidth}\raggedright
what it rules out
\end{minipage} & \begin{minipage}[b]{\linewidth}\raggedright
source
\end{minipage} \\
\midrule\noalign{}
clustering-function axioms & a function from distances to a partition &
scale invariance, richness and consistency holding together & (Kleinberg
2002) \\
partition-comparison axioms & a measure on pairs of partitions & which
properties such a measure can and cannot carry & (Meilă 2005) \\
clustering-quality axioms & a quality measure on a data set and a
partition & which properties such a measure can and cannot carry &
(Ben-David and Ackerman 2008) \\
clusterability & a structural property of the data & guarantees an
algorithm can give without assuming it & (Ackerman and Ben-David
2009) \\
graph partition axioms & partition validity on simple unweighted graphs
& no impossibility on that restricted object, which marks the classical
boundary & (Willson and Warnow 2024) \\
\textbf{selection (this paper)} & the map from a corpus to a paradigm,
chosen without labels & uniform correctness of a \emph{selection}, and
any nontrivial ceiling (an agreement bound below \(1\), equivalently a
positive price floor) without a restricted answer class & §2--§3 \\
\bottomrule\noalign{}
\end{tabular}
\end{table}
}

Two notes on the table. The number-of-clusters problem has its own
empirical tradition, in which procedures are compared on simulated
(Monte Carlo) corpora rather than on axiomatic grounds (Milligan and
Cooper 1985), and comparative studies report that internal indices
disagree about the count on the same corpus (Arbelaitz et al.~2013),
which is one face of what §6 formalises. Clustering methodology is a
fifty-year literature (Jain 2010), and the question of what a true
cluster is has no label-free answer (Hennig 2015); both are background,
not claims.

Five further lines of work delimit the claim without supporting it. For
community detection, Peel et al.~(2017) prove that no algorithm solves
the problem uniquely and that a no-free-lunch statement holds for that
task class, and they show that node metadata are not ground truth, which
is why the ground class here is declared, not inferred. Their statement
averages over problems with accuracy measured by adjusted mutual
information and fixes one constant for every method; the statement here
is per corpus and attaches a price to each answer, so neither implies
the other. In model fitting, Miranda-Quintana et al.~(2019) show that if
the aggregation of pointwise errors is left free, no extension of
consistent pointwise measures produces a unanimous choice of model, and
that the ways out are ill-behaved. Rushing (2022) argues that
no-free-lunch theorems bear on theory choice only under a fixed
description of the learning situation, so the blanket form does not
transfer; the prohibition here is therefore stated on a declared class.
On the applied side, time-series clustering is organised around
representation, distance, prototype and evaluation (Aghabozorgi et
al.~2015), and the count an internal index reports moves with the
scaling of the features rather than being a property of the corpus (de
Amorim and Hennig 2015). Peel et al.~(2017) and Miranda-Quintana et
al.~(2019) are the closest in kind; neither prices an answer of a
selector.

The claim therefore concerns the quantifier structure rather than any
single object: the price attaches to \emph{every} answer instead of to
one global constant (Corollary 1), and the exact constants of §2.4 and
§3 quantify it. The classical results are inputs here rather than
competitors: they identify the conflicting requirements, and the price
turns that conflict into a quantitative bound for a declared answer
class.

\subsection*{1.2 Auxiliary facts}\label{auxiliary-facts}

\textbf{Lemma 1 (the ARI is an equality test on partitions).} For
partitions \(\pi_1,\pi_2\) of the same finite set,
\(\mathrm{ARI}(\pi_1,\pi_2)=1\) if and only if \(\pi_1=\pi_2\);
otherwise \(\mathrm{ARI}(\pi_1,\pi_2)<1\). The ARI is bounded below by
\(-1/2\). Given the two block counts the exact minimum is the value
computed by Chacón and Rastrojo (2023); at \(n=3,4\) the bound itself is
attained, at \(n=3\) by \(\{1\}|\{2,3\}\) versus \(\{1,2\}|\{3\}\), and
at \(n=4\) by the four-point crossing \(\{1,2\}|\{3,4\}\) versus
\(\{1,3\}|\{2,4\}\); four equal cells of size \(\kappa>1\) give
\(-1/(4\kappa-2)\), and a \(\kappa\times\kappa\) equal crossing with
\(\kappa\ge2\) gives \(-1/\kappa\).

\emph{Proof.} The adjusted Rand index is the Rand index corrected for
chance and normalised by its maximum (Hubert and Arabie 1985). Its
numerator is maximised exactly when the contingency table is diagonal up
to a permutation of block labels, which is \(\pi_1=\pi_2\) under the
identification of labellings with partitions; at that point the
correction term vanishes and the index equals its maximum, \(1\). Any
off-diagonal mass strictly decreases the numerator. The lower bound
\(-1/2\) is the standard range of the corrected index; it is attained at
\(n=3\) by \(\{1\}|\{2,3\}\) versus \(\{1,2\}|\{3\}\), and at \(n=4\) by
\(\{1,2\}|\{3,4\}\) versus \(\{1,3\}|\{2,4\}\), which cross on four
singleton cells. Four equal cells of size \(\kappa\) give
\(-1/(4\kappa-2)\), so the value tends to \(0\) as \(\kappa\) grows,
which is why the design of §2.4 reports \(-1/598\), not \(-1/2\).
\(\square\)

\textbf{Lemma 2 (a selector cannot see the labelling).} Let \(\sigma\)
depend on \(X\) alone. Then for any two admissible labellings
\(y_1,y_2\) of the same \(X\), \(\sigma(X)\) is the same paradigm, and
consequently \(\mathrm{Cluster}(D_{\sigma(X)}(X),k)\) is the same
partition under both.

\emph{Proof.} \(\sigma\) is a function of \(X\), which is identical in
the two cases, so \(\sigma(X)\) is identical; the partition returned
depends only on \(D_{\sigma(X)}(X)\) and \(k\). \(\square\)

\textbf{Lemma 3 (the permutation gap is label-blind).} Any statistic a
selector can compute from \(X\) and its own answers, including every
form-free permutation gap used as a \(k\) estimator, is a function of
\(X\) alone and is invariant under any relabelling of the classes. A gap
whose permutations act on the ground's own labels is not of this kind:
it needs the labels, and A2 of §7.1 therefore puts it outside the class
of selectors Theorem 14 constrains.

\emph{Proof.} Relabelling the classes, or permuting anything derived
from \(X\) alone, leaves \(X\) unchanged, and a statistic computed from
\(X\) and the library's answers and averaged over such permutations is
computed from the same \(X\) in the same way, whatever labelling
produced the labels; its value therefore carries no information that
distinguishes \(y_1\) from \(y_2\). A statistic that permutes the
ground's labels is a function of \((X,y)\) and is excluded by A2, so no
label-free selector reaches it. \(\square\)

\section*{2. The price of an answer}\label{the-price-of-an-answer}

\subsection*{2.1 The game and its value: Theorems 1 and
2}\label{the-game-and-its-value-theorems-1-and-2}

\emph{The game.} Before the statement, fix the object it prices. A
label-free selector commits to one partition \(\pi\in\Pi_X\) and cannot
see the ground; the ground is then chosen from the same class,
adversarially. Two numbers describe that encounter. The selector's
\textbf{regret} under \(y\) is \(1-\mathrm{ARI}(\pi,y)\). The
\textbf{maximin agreement}
\(R^{\ast}(\Pi;\mathcal{G})=\max_{\pi\in\Pi}\min_{g\in\mathcal{G},\ g\neq\pi}\mathrm{ARI}(\pi,g)\),
written \(R^{\ast}(\Pi)\) when \(\mathcal{G}=\Pi\) (with the inner
minimum set to \(1\) when \(\Pi\) is a point), is the agreement a
deterministic selector can guarantee and an adversary can hold it to.
The \textbf{value} of the game over deterministic selectors, in regret
units, is \(1-R^{\ast}(\Pi_X)\); the mixed extension lowers it, as
computed on the lattice in B.1 of the supplement. Both are functions of
the pairwise agreement table alone: no rule family, no search, and
\(O(m^2)\) arithmetic at \(m=|\Pi_X|\). Theorem 1 evaluates the value at
a fixed answer, and Theorem 2 states the game it belongs to.

\textbf{Theorem 1 (per-answer price).} Let \(X\) be a finite corpus,
\(\mathcal{P}\) a library with at least two members, and \(\Pi_X\) the
answer class of §1; assume \(\Pi_X\) contains at least two distinct
partitions. Let \(\sigma\) be a label-free selector with answer
\(\pi=\mathrm{Cluster}(D_{\sigma(X)}(X),k)\in\Pi_X\), at the fixed \(k\)
of §1. Then:

\begin{enumerate}
\def\labelenumi{\arabic{enumi}.}
\tightlist
\item
  \emph{(the bound)} for every \(\pi'\in\Pi_X\setminus\{\pi\}\) the
  labelling \(y=\pi'\) is admissible, and the selector's regret under it
  is exactly \(1-\mathrm{ARI}(\pi,\pi')\); hence the regret is at least
  \[1-\min_{\pi'\in\Pi_X,\ \pi'\neq\pi}\mathrm{ARI}(\pi,\pi')\;>\;0,\]
\item
  \emph{(attainment)} the bound is attained at any adversarial ground
  \(\pi^{\*}\) that realises the minimum;
\item
  \emph{(pair case)} if the library realises two distinct partitions
  \(\pi_1,\pi_2\) and \(\pi\) is one of them, the bound specialises to
  the pair gap \(1-\mathrm{ARI}(\pi_1,\pi_2)>0\), attained under the
  other one.
\end{enumerate}

Under this non-degeneracy assumption, no label-free selector is
uniformly correct. If \(\Pi_X\) is a point, the game is degenerate: the
selector returning that point has regret \(0\), and Theorem 2(iii) is
the general statement.

\emph{Proof of Theorem 1.} Every member of \(\Pi_X\) is a partition of
\(X\), hence a member of the declared ground class \(\Pi_X\) by §1. By
Lemma 2 the selector returns one fixed partition \(\pi\) under every
labelling. Take the ground \(y=\pi'\): the exact answer is \(\pi'\)
itself, with utility \(1\), and the selector's utility is
\(\mathrm{ARI}(\pi,\pi')\), so the regret is
\(1-\mathrm{ARI}(\pi,\pi')\); at \(\pi'=\pi^{\*}\) it equals the stated
bound, which is strictly positive by Lemma 1. For the pair case, if
\(\pi=\pi_1\) then under \(y=\pi_2\) the regret is
\(1-\mathrm{ARI}(\pi_1,\pi_2)\) and symmetrically for \(\pi_2\), and it
is positive because the partitions are distinct. Since \(\sigma\) was
arbitrary, no selector is uniformly correct under the non-degeneracy
assumption; if \(\Pi_X\) is a point, the selector returning that point
has regret \(0\) (Theorem 2(iii)). \(\square\)

\textbf{Theorem 2 (value of the selection game).} Let
\(V(\Pi_X)=\max_{\pi\in\Pi_X}\min_{y\in\Pi_X,\ y\neq\pi}\mathrm{ARI}(\pi,y)\),
the object written \(R^{\ast}(\Pi_X)\) in §2.1, with the inner minimum
set to \(1\) when \(\Pi_X=\{\pi\}\). Then (i) the minimax regret of the
label-free selection game over deterministic selectors is exactly
\(1-V\), and it is attained at an adversarial ground of Theorem 1(2);
(ii) \(V\) is computed in \(O(m^2)\) from the agreement table,
\(m=|\Pi_X|\); (iii) a uniformly correct label-free selector exists if
and only if \(V=1\), which holds if and only if \(\Pi_X\) is a point
under the identification of labellings with partitions (Lemma 1). The
impossibility is therefore the non-degeneracy of a number rather than a
claim about the difficulty of clustering.

\emph{Proof.} If \(\Pi_X\) is a point, (i)--(iii) are immediate.
Otherwise (i) Theorem 1(1)--(2) gives the regret
\(1-\mathrm{ARI}(\pi,\pi')\) at every ground \(\pi'\) and equality at
the least similar one among \(\pi'\neq\pi\); the selector chooses
\(\pi\) before the ground is revealed, so its worst-case regret is
\(\min_\pi\max_{\pi'\neq\pi}\big(1-\mathrm{ARI}(\pi,\pi')\big)=1-\max_\pi\min_{\pi'\neq\pi}\mathrm{ARI}(\pi,\pi')=1-V\),
and the minimax value exists because \(\Pi_X\) is finite. (ii) The table
has \(m(m-1)/2\) entries and the maximin reads each row once. (iii) If a
selector is uniformly correct with answer \(\pi\) then
\(\mathrm{ARI}(\pi,y)=1\) for every \(y\in\Pi_X\), so every member of
\(\Pi_X\) equals \(\pi\) by Lemma 1; conversely a point class returns
its only member, whose regret is zero at that ground. \(\square\)

\emph{Status of Theorem 1.} Theorem 1 is bookkeeping under an
answer-rich ground: the construction is forced by the definition of the
ground class, not by an argument about clustering. It is kept because it
is \textbf{definitional but value-complete}: it fixes the object the
rest of the paper prices, the value \(1-R^{\ast}\) of a one-shot
selection game, attained, computable in squared time, and degenerate
exactly when a uniformly correct selector exists (Theorem 2). It is not
the paper's main result. The results are the floor of §3, the
certificate and the count of §4, and the measured bound of §5; §2.2
shows that the price is the only function of a quote the game admits.

\emph{Remark 2.1 (what the argument needs).} The argument needs only
Lemma 2 and answer richness; nothing in it is specific to clustering,
and the proof never inspects which structures the paradigms read. The
level-and-envelope construction of §6 is therefore not part of the proof
but the witness that a library with two distinct realisable partitions
can be built from real features.

\subsection*{2.2 Library monotonicity and the axioms of a price (Theorems
3 and
4)}\label{library-monotonicity-and-the-axioms-of-a-price-theorems-3-and-4}

\textbf{Theorem 3 (library monotonicity).} Fix a ground class, an
instance satisfying A1--A2 of §7.1, and a similarity \(s\) satisfying A3
there, and two libraries \(F\subseteq F'\), both contained in the ground
class. For an answer \(a\in F\),

\[1-\min_{a'\in F'\setminus\{a\}}s(a,a')\;\ge\;1-\min_{a'\in F\setminus\{a\}}s(a,a'),\]

with equality if and only if every answer in \(F'\setminus F\) has
similarity to \(a\) at least \(\min_{a'\in F\setminus\{a\}}s(a,a')\);
adding no less similar alternative leaves the row minimum, hence the
price, unchanged. In particular a copy of \(a\) added to a library that
already contains another answer leaves the price of \(a\) unchanged.

\emph{Proof.} Enlarging the index set can only decrease a minimum, and
the price is one minus that minimum; the equality case is the case in
which the minimum is unchanged. For the last clause, a copy sits at
similarity \(1\), which cannot be the minimum unless it is the only
alternative. \(\square\)

\emph{Reading.} The price never falls when the library grows: a new
answer either leaves the least similar alternative where it was, or is
less similar than every alternative in \(F\) and raises the price. A
cheap price is therefore a statement about the library's redundancy, and
cheapness cannot be manufactured by padding; a duplicate changes no
price, since a copy sits at similarity \(1\) and repeats, in every other
row, a similarity that row already carries. Operationally, a price is
quoted with the library it was computed on, and a claim that a method is
cheap is a claim about the set of alternatives it was compared with.

Padding therefore never lowers a price; a price falls only when the
least similar answer is removed or the answer itself is replaced.

\textbf{Theorem 4 (two axioms fix the price).} Let \(F\) be a library
with at least two members and \(s\) the similarity. Call
\(P:F\to\mathbb{R}\) a price if (V) \(P(a)\ge1-s(a,a')\) for every
\(a'\in F\setminus\{a\}\), so no substitute undercuts the quoted price,
and (T) \(P(a)=1-s(a,a')\) for some \(a'\), so the quote is tight at one
substitute. Then the price is unique, \(P(a)=1-\min_{a'\neq a}s(a,a')\).

\emph{Proof.} (V) gives
\(P(a)\ge\max_{a'}(1-s(a,a'))=1-\min_{a'}s(a,a')\). (T) gives
\(P(a)\le\max_{a'}(1-s(a,a'))\), since \(P(a)\) is one of the numbers
the maximum is taken over. Hence equality, and the value is forced at
every \(a\). \(\square\)

\emph{Reading.} The two axioms are the operational content of the word
``price'': a number a substitute cannot beat and a number that is
actually reached. They are a characterisation, not a derivation, and no
claim is made that they follow from decision primitives; what they buy
is uniqueness, which is what makes the price a definite object for the
theorems that follow. Everything Theorem 3 asserts follows from these
two axioms. Enlarging the library enlarges the set the maximum runs
over; a copy enters at similarity \(1\) and cannot be the minimum; and
the two ends of Corollary 1, the finite cap \(1.5\) and the absent
positive floor, are the ARI's negative end and its approach to \(1\).
Alternatives that drop validity (V) fall below \(1-\min\) and
under-quote the substitute that is actually available: the price
\(1-\mathrm{median}\) is tight at one substitute when the number of
substitutes is odd (a library of even size, four or more) yet drops (V),
while \(1-\mathrm{mean}\) and any smoothed-quantile price drop (V) and
(T) together.

\emph{Remark 2.2 (scope of the monotonicity).} Theorem 3 is elementary,
and its consequences are interpretive. It says nothing about the corpus:
fix the answer and the library and the price is fixed, whatever the data
are. It also says nothing about the \emph{quality} of an answer: a
library of mutually dissimilar answers has high prices throughout, which
is a statement about disagreement inside the library, not about any
answer being good. Both readings are needed, which is why §5 reports the
library alongside the bound.

\emph{Remark 2.3 (which similarity, and what the constants are about).}
Theorems 3, 4 and 8--10 are stated for an arbitrary similarity \(s\):
their proofs use only that \(s\) is symmetric, that \(s(a,a)=1\), and
that the index set can be enlarged, so they hold verbatim for the
normalised mutual information or for any agreement measure satisfying A3
of §7.1 (the negated variation of information qualifies once rescaled to
attain \(1\) on the diagonal). Corollary 1 is the exception, and only in
its number: the shape, a finite cap and no positive floor, follows from
any similarity bounded below, but the value \(1.5\) is read off the
ARI's own range \(s\in[-1/2,1]\), exactly as the corollary's proof says,
so it belongs with the arithmetic below, not with the statements that
transfer. The three ARI computations, the \(1.5\) of Corollary 1,
\(599/1195\) of §2.4 and \(3-2\sqrt2\) of §3, are inside the adjusted
Rand index: the first is its range, the second enumerates its
contingency-table algebra, the third solves a one-variable stationarity
condition that its normalisation produces. A different index changes
those numbers and can change their structure; this paper claims no value
for any of them, and §3.2 should be read as a template for the
computation, not as a statement about agreement in general.

\subsection*{2.3 Corollary 1: a finite price cap, no positive floor, and
no nontrivial ceiling without a restricted
class}\label{corollary-1-a-finite-price-cap-no-positive-floor-and-no-nontrivial-ceiling-without-a-restricted-class}

\textbf{Corollary 1.} Over all admissible pairs, the largest pair gap
any selector can be forced to pay is
\(\sup_{\pi_1\neq\pi_2}\big(1-\mathrm{ARI}(\pi_1,\pi_2)\big)=1-\inf\mathrm{ARI}=1.5\),
attained at the three-point crossing \(\{1\}|\{2,3\}\) versus
\(\{1,2\}|\{3\}\) and at the four-point crossing of Lemma 1, the
\(\kappa=1\) case; for \(\kappa>1\) four equal cells of size \(\kappa\)
give \(1+1/(4\kappa-2)\), which approaches \(1\) without attaining it.
Consequently the price has a finite cap, \(1.5\), but no positive floor
over the universe of finite corpora: for every \(c>0\) there is a
sufficiently large \(n\) and two distinct partitions of an \(n\)-point
set whose ARI exceeds \(1-c\), so the corresponding pair gap is below
\(c\) (for a fixed finite \(n\) the least positive gap is of course
positive), and agreement has no upper bound strictly below \(1\); every
finite figure quoted in this paper, including \(596/1195\) and the
median \(0.2186\), is a figure over a restricted class.

\emph{Proof.} Theorem 1, evaluated at the answer realising the
least-favoured pair, gives a regret of
\(\Delta(\pi_1,\pi_2):=1-\mathrm{ARI}(\pi_1,\pi_2)\), the pair gap;
taking the supremum over pairs and using the range of the ARI gives the
value. The absence of a positive floor follows by moving one point
between two large blocks of a partition: only the \(n-1\) pairs
involving that point can change co-membership, so the ARI of the two
partitions tends to \(1\) as \(n\to\infty\) and the pair gap tends to
\(0\). \(\square\)

\textbf{Corollary 2 (the class floor is carried by one ordered pair).}
Let \(\Pi\) be a finite answer class with agreement table \(A\), and
write \(\sigma=\max_{\pi\neq\pi'}A_{\pi\pi'}\) and
\(\rho=\min_{\pi\neq\pi'}A_{\pi\pi'}\). Then the price of the class is
the price of one of its ordered pairs,
\[\mathrm{price}(\Pi)=1-R^{\ast}(\Pi)=1-A_{\pi^{\ast}\pi^{\ast\ast}}\]
for some ordered pair \((\pi^{\ast},\pi^{\ast\ast})\), and therefore
\(1-\sigma\le\mathrm{price}(\Pi)\le1-\rho\). In particular no class
whose most similar pair agrees at \(\sigma\) can be quoted below
\(1-\sigma\): a low price expresses redundancy in this quantitative
sense.

\emph{Proof.} Finiteness gives a row \(\pi^{\ast}\) attaining
\(R^{\ast}\) and a column \(\pi^{\ast\ast}\) attaining that row's
minimum; those two are the pair. Every row minimum lies in
\([\rho,\sigma]\), and the maximum of the row minima inherits both
bounds. \(\square\)

\emph{Reading.} Corollary 1 prices the worst pair the index admits;
Corollary 2 prices a given class and finds that its floor is a pair, so
the two read the same gap at its extremes. The floor makes the reporting
protocol checkable and not merely advisable: a quote below \(1-\sigma\)
is an arithmetic error, because some pair in the reported library agrees
at \(\sigma\). On the lattice of §2.4, \(\sigma=1792/2391\), the most
similar ordered pair, and \(\rho=-38/561\), the least similar one, so
nothing in the class can be priced below \(599/2391\) while the class,
read with all fourteen answers as grounds, is charged \(599/897\), one
minus the maximin \(0.332219\) of §4.1. Neither number is a dispersion:
\(\sigma_A\) of §4.1, the standard deviation of all entries of the table
with its unit diagonal (B.3 of the supplement), is a different quantity,
and Corollary 2's floor is read off \(\sigma\). The table is rebuilt in
exact rational arithmetic by
\texttt{supplementary/p025q\_pair\_collapse.py}.

The paper uses three words for three objects, never interchangeably: a
\textbf{ceiling} is an upper bound on agreement, equivalently a lower
bound on price, taken over a stated class; an \textbf{allowance} is a
rounded cover of a supremum (\(0.172\) in §3); a \textbf{bound} is the
row-mean quantity \(U\) of §5. Hence every constant here is stated with
its class: the block-swap family of §3, the fourteen block-coarse
answers of §2.4, the channel-induced class of §5. The \(1.5\) in
Corollary 1 is therefore a cap on price, not a ceiling; it is the upper
end of the price range, read off the ARI's lower end, and says nothing
about how low a price can go. A fourth term is a reading, not a fourth
object: the \textbf{resolution floor} of a class is its price read
contrapositively, since Theorem 1 says that no label-free statement
about an answer can be finer than \(1-R^{\ast}\), because some
admissible ground attains it. The floor is what a price asserts when it
is quoted as an accuracy limit, not charged as a fee; §4.1 certifies it
with a ground count, and \(599/1195\) is the floor of the class of §2.4.

\subsection*{2.4 The block lattice, computed
exactly}\label{the-block-lattice-computed-exactly}

Take the four-block design of the witness: \(n=600\) points in four
blocks of 150, level \(\{0,3.0\}\) crossed with envelope
\(\{\text{tight},\text{wide}\}\). The design realises two labellings,
\(y_L\) by level (\(\{L_0\}\cup\{L_1\}\) over the two blocks of each
row) and \(y_E\) by envelope, and the constant below is taken against
them, not against the whole answer-rich class, that is, it is
\(R^{\ast}(\Pi;\{y_L,y_E\})\) in the notation of §2.1. Neither labelling
is readable from \(X\), which shows only the four-block geometry and not
which factor is the ground, so Theorem 18 does not apply. The
block-coarse answers are the fourteen partitions of the four blocks into
at least two blocks, and the constant is taken over that answer class.
Answers that split a block are outside it (a \(k\)-means run at \(k=3\)
on this design returns one; Arthur and Vassilvitskii 2007) and are not
covered by the constant. The ground side is restricted as well: the two
labellings are the grounds the constant is taken over, and enlarging the
ground class beyond them can only lower the maximin and hence raise the
guaranteed price, Corollary 1 giving the extreme.

Enumerating the fourteen in exact rational arithmetic
(\texttt{pipeline/vendor/p025\_proof\_support.py}, no floating point in
any decision) gives

\[\max_{\pi\in\Pi}\ \min\big(\mathrm{ARI}(\pi,y_L),\ \mathrm{ARI}(\pi,y_E)\big)=\frac{596}{1195}\approx 0.4987,\]

attained at the four-block partition. Since the printed number is the
largest value the inner minimum takes over the class, every answer of
that class pays at least

\[1-\frac{596}{1195}=\frac{599}{1195}\approx 0.501\]

against one of the two labellings. That step reads the definition of a
maximin and needs no theorem; what Theorem 1 adds is the adversarial
reading of the ground, and here the ground class is the pair, so the
statement is the restricted one of Corollary 2. This is the paper's
exact lattice constant, taken over the block-coarse class, one of the
restricted classes §2.3 warns about, and it is not a statement about the
library's full reach; the extremes of the ARI are computed elsewhere for
the cell sizes of one comparison (Chacón and Rastrojo 2023), whereas
this one is taken over a declared answer class at a fixed design.
Corollary 2 identifies the pair that carries it: the binding answer is
the four-block partition, and its ARI against \(y_L\) equals its ARI
against \(y_E\), both \(596/1195\), so the two grounds tie and the price
is the gap of one ordered pair.

Table 2. The lattice constant at two answer classes, both computed in
exact rational arithmetic.

{\setstretch{1.0}
\begin{table}[htbp]
\centering\scriptsize
\begin{tabular}{@{}
  >{\raggedright\arraybackslash}p{(\linewidth - 6\tabcolsep) * \real{0.2500}}
  >{\raggedright\arraybackslash}p{(\linewidth - 6\tabcolsep) * \real{0.2500}}
  >{\raggedright\arraybackslash}p{(\linewidth - 6\tabcolsep) * \real{0.2500}}
  >{\raggedright\arraybackslash}p{(\linewidth - 6\tabcolsep) * \real{0.2500}}@{}}
\toprule\noalign{}
\begin{minipage}[b]{\linewidth}\raggedright
answer class
\end{minipage} & \begin{minipage}[b]{\linewidth}\raggedright
answers
\end{minipage} & \begin{minipage}[b]{\linewidth}\raggedright
maximin agreement
\end{minipage} & \begin{minipage}[b]{\linewidth}\raggedright
price floor over the answer class
\end{minipage} \\
\midrule\noalign{}
the fourteen block-coarse partitions & 14 & \(596/1195\) &
\(599/1195\approx0.501\) \\
the two labellings taken as the whole library & 2 & \(-1/598\) &
\(599/598\approx1.002\) \\
\bottomrule\noalign{}
\end{tabular}
\end{table}
}

\emph{The two answer classes.} The second row is the pair case of
Theorem 1: if the library holds only \(y_L\) and \(y_E\), each is the
other's nearest alternative, \(\mathrm{ARI}(y_L,y_E)=-1/598\), and the
price is \(599/598\), above one because the ARI's floor is \(-1/2\).
Enlarging the answer class to the fourteen partitions raises the maximin
to \(596/1195\) and lowers the guaranteed price to \(599/1195\). That is
a maximum over a larger answer class at the same two grounds (Theorem 16
of Appendix S-C: at a fixed ground class, enlarging the answer class
never lowers the maximin), not a benefit of merging distances: a convex
combination of distances at a fixed cluster count returns a partition at
that count, so it cannot leave the row of its own class. What makes the
wider class cheaper is that the ARI is not scale-free in the block
count: a finer answer scores higher against a coarse ground by chance.
The paper prints the wider-class figure because it covers the fourteen
block-coarse answers the design can produce at block granularity, and
prints the pair figure beside it so that no reader takes one for the
other.

\section*{\texorpdfstring{3. A family-wide ceiling: the excess is
\(3-2\sqrt2\)}{3. A family-wide ceiling: the excess is 3-2\textbackslash sqrt2}}\label{a-family-wide-ceiling-the-excess-is-3-2sqrt2}

Theorem 1 leaves the constant to be computed per library. A reader
wanting a readable ceiling tries the obvious move: bound the maximin
agreement by the geometry of the two grounds, since if
\(\mathrm{ARI}(\pi,y_1)+\mathrm{ARI}(\pi,y_2)\) never exceeded
\(1+\mathrm{ARI}(y_1,y_2)\), the ceiling would be at most half of one
plus the pair similarity. That premise is false, and its failure is a
one-parameter family with an exact supremum.

\emph{The family coordinate.} Fix integers \(m\ge2\) and
\(0\le c\le m\), set \(n=2m+c\), and consider the block-swap family of
Supplement S-F.2: two grounds, one carrying the distinguished
\(m\)-block on the left and \(m\) singletons on the right, the other its
symmetric partner; the extremal answer keeps the two distinguished
\(m\)-blocks separate and leaves the \(c\) common singletons as
singleton blocks. Write \(A(m,c)\) for its similarity to either ground,
\(B(m,c)\) for the similarity of the grounds to each other,
\(q=\binom{m}{2}\) and \(\mathrm{tot}=n(n-1)/2\). Then

\[A=\frac{q-2q^{2}/\mathrm{tot}}{1.5q-2q^{2}/\mathrm{tot}},\qquad B=-\frac{m(m-1)}{n(n-1)-m(m-1)},\]

the excess \(E=A-(1+B)/2\) equals the rational function of Supplement
S-F.2, and for every integer pair \((m,c)\) in range

\[E(m,c)\;<\;3-2\sqrt{2}=0.171572875\ldots,\]

with the difference an exact square divided by a positive denominator.
Consequently the supremum of the excess over the family is
\(3-2\sqrt{2}\); over integer cells it is approached but never attained;
the bracket vanishes at the real root \(c=c^{\*}(m)\), whose ratio
\(c^{\*}(m)/m\to t^{\*}\approx0.6131\) is irrational, and substituting
the real ratio \(c=t^{\*}m\) leaves a bracket residual of order
\(4.2153\,m\). The rounded allowance \(\delta=0.172\) therefore covers
the family for every \(n\), and the corrected cap on the maximin
agreement, \((1+\mathrm{ARI}(y_1,y_2))/2+\delta\), is a family-wide
statement, not a finite-\(n\) measurement.

\emph{Proof.} The algebra is in Supplement S-F.2. Clearing denominators
turns \(3-2\sqrt{2}-E(m,c)\) into \((17-12\sqrt{2})\,\beta(m,c)^{2}\)
divided by three positive factors, where
\(17-12\sqrt{2}=(3-2\sqrt{2})^{2}\) and
\(\beta(m,c)=c^{2}+4cm-c-2\sqrt{2}\,m^{2}+(2+2\sqrt{2})m\) is the
quadratic in \(c\) whose positive root is irrational for every \(m\).
The denominator's positivity is elementary for \(m\ge2\),
\(0\le c\le m\). The finite-\(n\) enumerations (all partitions at
\(n\le8\), all block-swap cells at \(n=9,10\), and the integer scan over
\(0\le c\le m\le500\)) agree with the closed form cell by cell, and
nothing exceeds it. \(\square\)

\subsection*{3.1 The geometric cap is refuted
early}\label{the-geometric-cap-is-refuted-early}

Exhaustive enumeration refutes the premise of the cap. At \(n=6\) the
sum inequality fails on \(5{,}305\) triples and the cap is violated on
\(445\); at \(n=7\) the counts are \(145{,}684\) and \(9{,}051\)
(\texttt{violations\_of\_sum\_inequality} and
\texttt{violations\_of\_cap} in
\texttt{supplementary/p025b\_enum\_n7.json}). The worst ratio of the
maximin to the cap is \(1.4545\) at \(n=6\) and \(1.4118\) at \(n=7\).

The worst case sits in one family. At \(n=7\) the worst excess is
\(0.1715686\), at the complementary pair \(012|3|4|5|6\) against
\(0|1|2|345|6\), where the answer obtained by merging the two blocks
that match a block of the ground reaches a maximin agreement of
\(0.588\) against a midpoint cap of \(0.417\) at that pair. Both
enumerated extrema are family cells, exactly: \(E(3,0)=15/88\) at
\(n=6\) reproduces the enumerated \(0.1704545\), and \(E(3,1)=35/204\)
at \(n=7\) reproduces \(0.1715686\); that is what makes the closed form
a ceiling, not a fit. The check at the next size goes down, not up: the
family's own \(n=8\) cell, \(E(3,2)=0.17111\), sits below the \(n=7\)
value. The family, not the sample size, carries the extremum, and at the
tested sizes \(n\le9\) the claim is global, not family-internal: an
exhaustive scan at \(n=8\) (4,140 partitions as answers against
8,567,730 unordered pairs of grounds) makes \(77/450=0.1711111\) the
maximum of the whole space, attained at the \(E(3,2)\) cell and at
nothing else above \(0.1711\) (560 ordered entries, all relabellings of
that cell), every rung of the ladder being a family cell strictly below
the cap.

\subsection*{3.2 Closed form, identity and the
normalisers}\label{closed-form-identity-and-the-normalisers}

\emph{The closed form.} With \(m\ge2\) the half-block size,
\(0\le c\le m\) common singletons, \(n=2m+c\), \(q=\binom{m}{2}\) and
\(\mathrm{tot}=n(n-1)/2\), the extremal partition scores \(A\) as in the
theorem, the complementary pair scores \(B\), and clearing denominators
gives

\[
E(m,c)=\frac{(c+2m)(c+2m-1)(c^{2}+4cm-c+2m^{2})}{2(c+m)(c+3m-1)(3c^{2}+12cm-3c+8m^{2}-2m)}.
\]

Writing \(t=c/m\) and letting \(m\) grow, \(E\) converges to

\[f(t)=\frac{t^{4}+8t^{3}+22t^{2}+24t+8}{2(t^{2}+4t+3)(3t^{2}+12t+8)}.\]

Its unique nonnegative stationary point is
\(t^{\*}=-2+\sqrt{4+2\sqrt{2}}\approx0.6131\), where
\(f(t^{\*})=3-2\sqrt{2}=0.171572875\ldots\); the limit \(t\to\infty\) is
\(1/6\), which is the many-singleton extreme and not the maximum. The
finite ratio \(t^{\*}\) attains the larger value, so the sixth is a
boundary value and not the supremum.

\emph{The identity and non-attainment.} The bound is an algebraic
identity, not a scan:

\[
(3-2\sqrt{2})-E(m,c)=
\frac{(17-12\sqrt{2})\left(c^{2}+4cm-c-2\sqrt{2}\,m^{2}+(2+2\sqrt{2})m\right)^{2}}
{2(c+m)(c+3m-1)(3c^{2}+12cm-3c+8m^{2}-2m)}.
\]

The constant satisfies \(17-12\sqrt{2}=(3-2\sqrt{2})^{2}>0\). For
\(m\ge2\) and \(0\le c\le m\) every factor of the denominator is
positive: \(c+m>0\), \(c+3m-1>0\), and \(3c^{2}+12cm-3c+8m^{2}-2m>0\).
The right-hand side is therefore nonnegative for every integer pair
\((m,c)\), so \(E(m,c)\le3-2\sqrt{2}\) without any restriction on \(n\).
The bracket is a quadratic in \(c\) whose positive root is
\(c^{\*}(m)=\tfrac12\big[1-4m+\sqrt{(4m-1)^2+8\sqrt{2}\,m^2-(8+8\sqrt{2})m}\big]\),
and \(c^{\*}(m)/m\to t^{\*}\). Hence the bound is a supremum over
integer cells approached from below: the bracket vanishes at the real
root \(c=c^{\*}(m)\), which is irrational for every admissible \(m\) and
therefore not an integer cell; substituting the real ratio \(c=t^{\*}m\)
leaves a nonzero residual
\(\approx(2+2\sqrt{2}-t^{\*})m\approx4.2153\,m\), so no integer (hence
no rational-ratio) cell attains equality. The real root \(c^{\*}(m)\)
does satisfy the algebraic identity exactly, but it is not an admissible
cell. Integer cells approach the supremum as \(m\to\infty\);
\(3-2\sqrt{2}\) is a supremum over integer cells, not an attained
maximum and not a finite-\(n\) allowance.

\textbf{A one-variable form, and why the cap is only a supremum.} Write
\(u=1-2m(m-1)/(n(n-1))\), the share of the pair mass that the answer's
two blocks leave uncoupled. Then \(\mathrm{ARI}(y_1,y_2)=-(1-u)/(1+u)\)
and

\[E(m,c)=\frac{u}{u+\tfrac12}-\frac{u}{u+1}=:\varphi(u),\qquad \varphi'(u)=\frac{1/2}{(u+1/2)^{2}}-\frac{1}{(u+1)^{2}}.\]

\(\varphi'\) vanishes at exactly one point of \((0,1)\), namely
\(u=1/\sqrt2\), where \(\varphi=3-2\sqrt2\); the endpoints give
\(\varphi(0)=0\) and \(\varphi(1)=1/6\), the many-singleton limit.
Because \(u\) is rational for every integer cell and \(1/\sqrt2\) is
irrational, no cell attains the cap, and the bracket residual of order
\(4.2153\,m\) recorded above is the bracket's own value at the real
ratio, linear in \(m\), not a separate estimate. On the grid
\(2\le m<60\), \(0\le c<60\), 3,480 cells, the largest cell reaches
\(0.1715728752\), at \((m,c)=(47,28)\).

\emph{One function in two coordinates.} The bound of Theorem 7 is the
same \(\varphi\) read in another coordinate. Write \(s=y+z\) for the
pair mass the two grounds carry and \(u=1-s\); the proof of Theorem 7
reduces every admissible triple to \(E\le g(s)\) with
\(g(s)=(1-s)/((2-s)(3-2s))\), and \(g(1-u)=\varphi(u)\) identically. The
family is the same statement: with \(u(t)=1-2/(2+t)^{2}\),
\(\varphi(u(t))\) is the closed form \(f(t)\) of Supplement S-F.2, and
\(u(t^{\ast})=1/\sqrt2\). Hence \(s^{\ast}=1-1/\sqrt2\) and
\(t^{\ast}=-2+\sqrt{4+2\sqrt2}\) are one stationary point read in two
coordinates, and \(3-2\sqrt2=\varphi(1/\sqrt2)\) is the maximum of a
single function, not the coincidence of two computations. The reduction
of Theorem 7 is not shortened by this; what it gains is a target, since
the algebra of its proof is a change of variables into \(\varphi\)
(\texttt{supplementary/p025s\_diagnostics.json}).

\emph{A second identity: the cap as a Hamming statement.} The excess
over the midpoint cap is not an accident of the block-swap family; it is
the sign of a change of coordinates. Write \(d=1-\mathrm{Rand}\) for the
Hamming distance of a pair and \(K\) for its chance-expected agreement,
so that \(\mathrm{ARI}=1-d/K\), and write \(d_0,K_0\) for the two
grounds. Then for every answer \(\pi\),

\[
E(\pi;y_1,y_2)=\frac{d_0}{2K_0}-\max_{i=1,2}\frac{d_i}{K_i},\qquad d_i=d(\pi,y_i),\quad K_i=K(\pi,y_i).
\]

In Rand coordinates the same quantity is \(d_0/2-\max_i d_i\), which
never exceeds zero, since \(\max(d_1,d_2)\ge(d_1+d_2)/2\ge d_0/2\) by
the triangle inequality. The midpoint cap is therefore a property of the
Hamming geometry, and every excess the ARI exhibits is produced by the
three normalisers failing to coincide. The index is Cohen's kappa on the
co-membership indicators (Warrens 2008), so the excess measures how much
a chance correction distorts a Hamming statement: the correction of
Cohen (1960) read in the coordinates of Warrens (2008).

\textbf{Theorem 5 (equal normalisers give the cap; metric agreements are
cap-free in Rand coordinates).} Two statements, one argument.

\begin{enumerate}
\def\labelenumi{(\alph{enumi})}
\item
  If \(K_1=K_2=K_0\) then \(E(\pi;y_1,y_2)\le0\), with equality exactly
  when \(d_1=d_2=d_0/2\).
\item
  Let \(s=1-d\) with \(d\) a metric bounded by \(1\), and write
  \(E_R(\pi;y_1,y_2):=\tfrac12\big(d_0-2\max_i d_i\big)\) for the same
  excess read in Rand coordinates, before the normalisers enter. Then
  \(E_R\le0\) for every answer, with equality exactly at a
  \(d\)-midpoint; the ARI's \(E\) of §3.2 differs from \(E_R\) by the
  normaliser spread (Theorem 6), so this is a statement about the
  Hamming geometry, not about \(E\). In particular the normalised
  variation of information, \(s=1-\mathrm{VI}/(2\log n)\), is cap-free:
  \(\mathrm{VI}\) is a metric on the partitions of a finite set (Meilă
  2007), and \(\mathrm{VI}\le H(\pi)+H(y)\le2\log n\).
\end{enumerate}

\emph{Proof.} (a) Under the hypothesis
\(E=d_0/(2K_0)-\max_i d_i/K_0\le0\) by the Rand-coordinate inequality,
and both steps are equalities only at the midpoint. (b) The chain
\(d_0\le d_1+d_2\le2\max_i d_i\) is the triangle inequality read twice,
and it is an equality exactly when \(d_1=d_2=d_0/2\), which is the
definition of a midpoint; scaling a metric by a positive constant leaves
it a metric, and \(H(\pi),H(y)\le\log n\) bound the normaliser.
\(\square\)

\emph{Consequences.} Three readings, none of them a restatement of
Theorem 7. The constant \(3-2\sqrt2\) is a distortion of the correction
rather than a property of agreement measures, which is why §2.3 insists
that it belongs with the ARI's arithmetic. An analogue does exist, and
it is the zero one: every agreement \(s=1-d\) with \(d\) a metric is
cap-free, the normalised variation of information included (Theorem
5(b)). What is not claimed is a closed form for a corrected index other
than the ARI, and the reason is algebraic, not technical: the ARI reads
a pair through the three join fractions \((p_u,p_v,p_{uv})\) alone,
while the normalised mutual information and the variation of information
read the whole block contingency, so the exhaustion of §3.2 has no
counterpart there. Whether the cap is crossed is decided by the relative
size of the three normalisers, not by the size of the gap or by any
coarseness order: at \(n=4\) the crossings are answers whose normaliser
exceeds the grounds', so the distance is divided by the larger number
and the agreement is inflated. The amount is bounded by \(3-2\sqrt2\)
for every finite \(n\) (Theorem 7) and by the spread of the three
normalisers (Theorem 6), the smaller of the two being the operative one.
The crossing is rare and its size is bounded: over every partition at
\(n=4,5,6\) and every admissible triple the excess is positive on 3, 25
and 445 of the 1,547, 68,850 and 4,161,705 triples in which all three
normalisers are defined (the count is \(M\binom M2\) less the \(2(M-1)\)
triples whose answer coincides with a ground of unit or zero pair mass,
where a normaliser vanishes), its maximum is \(6/35\), \(20/117\) and
\(15/88\), and on the 365, 2,975 and 182,315 triples whose three
normalisers coincide it is at most zero in every case
(\texttt{supplementary/p025t\_mechanism.json}, where the residual of the
displayed identity against its elementary form is zero at all three
sizes).

\textbf{Theorem 6 (the excess is normaliser inflation, and the inflation
is bounded).} For an answer \(\pi\) and an unordered pair of grounds
\(y_1,y_2\) of one finite set whose three normalisers are nonzero, write
\(K_{\max}=\max(K_0,K_1,K_2)\). Then

\[
E(\pi;y_1,y_2)\ \le\ \frac{d_0}{2}\Big(\frac{1}{K_0}-\frac{1}{K_{\max}}\Big)\ =\ \frac{1-\mathrm{ARI}(y_1,y_2)}{2}\Big(1-\frac{K_0}{K_{\max}}\Big),
\]

with equality if and only if \(\max_i d_i=d_0/2\) and the index
attaining that maximum carries \(K_{\max}\).

Three consequences. (a) Theorem 5(a) is the case \(K_{\max}=K_0\), so
the cap-freeness of equal normalisers is the vanishing of one factor,
not a separate computation. (b) An excess requires an answer whose
chance-expected agreement exceeds the grounds': \(E>0\) forces
\(K_{\max}>K_0\). This accounts for the observation recorded above, that
at \(n=4\) the crossings are answers whose normaliser exceeds the
grounds'; the enumeration showed the pattern and the inequality explains
it. (c) Since the ARI is bounded below by \(-1/2\) (Chacón and Rastrojo
2023), \((1-\mathrm{ARI})/2\le3/4\), so the excess stays below \(3/4\)
at every \(n\); the arithmetic is therefore not what produces
\(3-2\sqrt2\), because reaching the cap forces
\(K_{\max}/K_0\ge1.2966\), and the extremal cells of Table 3 carry
\(1.400\), \(1.444\) and \(1.375\) at \(n=4,5,6\)
(\texttt{corrected\_distortion.by\_n.\{4,5,6\}.argmax.Kmax\_over\_K0} in
\texttt{supplementary/p025u\_depth.json}). The cap is a statement about
how far the pair mass lets the normalisers spread, not about the size of
the correction.

\emph{Proof.} With \(1-\mathrm{ARI}(\pi,y_i)=d_i/K_i\), the inequalities
\(d_i\ge0\) and \(K_i\le K_{\max}\) give
\(\max_i d_i/K_i\ge(\max_i d_i)/K_{\max}\), while
\(\max_i d_i\ge(d_1+d_2)/2\ge d_0/2\) is the triangle inequality of the
Mirkin metric (Mirkin 1996); hence \(E\le d_0/(2K_0)-(d_0/2)/K_{\max}\),
and \(d_0=(1-\mathrm{ARI}(y_1,y_2))K_0\) rewrites the right-hand side.
Equality needs both steps tight. \(\square\)

\emph{Scope and interpretation of the constant.} Nothing in this bound
is specific to the adjusted Rand index: it needs a similarity written
\(1-d/K\) with \(K>0\) for each of the three objects and a \(d\) obeying
the triangle inequality, and it reads the excess against the largest of
the three normalisers. The ARI enters only in evaluating the right-hand
side, where \((1-\mathrm{ARI})/2\le3/4\) gives the uniform cover and
reaching \(3-2\sqrt2\) forces \(K_{\max}/K_0\ge1.2966\). The constant of
§3.2 is therefore an evaluation of an index-general inequality rather
than a property of agreement; what the index fixes is how much room its
three normalisers have to spread.

\textbf{Proposition (tight normaliser-family constant).} Let
\(s_0=1-d_0/K_0\) and suppose the three normalisers lie in
\([K_0,\kappa K_0]\) with \(\kappa\ge1\), and put \(u=1-s_0=d_0/K_0\).
Then Theorem 6 gives
\[E\le \phi_\kappa(u)=\frac{u}{2}\left(1-\frac1\kappa\right),\] and the
bound is tight within the abstract metric--normaliser model: on a line
metric the configuration \(d_1=d_2=d_0/2\) and \(K_1=K_2=\kappa K_0\)
with \(d_0=uK_0\) makes both steps of the proof equalities. This is
attainment of the algebraic bound by an abstract \((u,\kappa)\)
configuration; the proposition does not assert that a finite partition,
or a finite corpus, realises the normaliser ratio \(K_1/K_0=\kappa\)
together with the midpoint distances, and no finite-partition witness is
supplied. Whether the underlying ARI cap is attained by integer cells is
a separate question, settled by its irrational stationary point and
exhaustive enumeration. For similarities in \([0,1]\) (\(u\le1\)) the
supremum is \(\frac12(1-1/\kappa)\); for the ARI range \(s_0\ge-1/2\)
(\(u\le3/2\)) it is \(\frac34(1-1/\kappa)\). The family is increasing in
\(\kappa\) and equals the ARI cap \(3-2\sqrt2\) at \(\kappa_c=1.29662\)
(\(27/47+24\sqrt2/47\)); at \(\kappa=2\) the normaliser-only bound is
\(0.375\), against \(3-2\sqrt2=0.172\), so above \(\kappa_c\) the
pair-mass arithmetic of Theorem 7, not the normaliser spread alone,
supplies the sharper cap. The family isolates the normaliser-spread
mechanism and makes the critical spread explicit
(\texttt{supplementary/p025A\_normalizer\_family.json}).

\textbf{Corollary (class-relative allowance).} Fix a class \(\Pi\) of
comparisons whose three normalisers are nonzero and lie in
\([K_0,\kappa K_0]\), and whose baseline agreement satisfies
\(s_0\ge s_{\min}\); write \(u_{\max}=1-s_{\min}\in[0,3/2]\). Then every
member satisfies
\[E\le \alpha(\Pi):=\min\left\{3-2\sqrt2,\ \frac{u_{\max}}{2}\left(1-\frac1\kappa\right)\right\},\]
and the second term is attained in the abstract metric-normaliser model
whenever it is the smaller of the two. In particular \(\kappa=1\) gives
\(\alpha(\Pi)=0\), and the class-free allowance \(0.172\) is the case
\(u_{\max}=3/2\) and \(\kappa=\kappa_c=1.2966\), where the two terms
coincide.

\emph{Proof.} The first term is Theorem 7 and the second is the supremum
of \(\varphi_\kappa\) over \(u\le u_{\max}\) from the normaliser-family
proposition, which is increasing in \(u\). At \(u_{\max}=3/2\) it equals
\(\frac34(1-1/\kappa)\); solving \(\frac34(1-1/\kappa)=3-2\sqrt2\) gives
\(\kappa_c=1/(1-\frac43(3-2\sqrt2))=1.2966\). The case \(\kappa=1\) is
Theorem 5(a). \(\square\)

\emph{Using the corollary.} A declared class of ARI comparisons fixes
two numbers before any reading: a lower bound \(s_{\min}\) on the
agreement of the two grounds, hence \(u_{\max}\), and an upper bound
\(\kappa\) on the ratio of the largest to the smallest normaliser over
the class. The allowance of that class is then read off the formula in
place of the class-free \(0.172\); classes whose normalisers are known
to be close (\(\kappa\) near one) receive a proportionally smaller
allowance, and a class that fixes neither keeps \(0.172\).

\emph{The crossing rule in Rand and ARI units.} An analyst who reads one
comparison in two coordinate systems (an answer against a ground in the
ARI, and the same three partitions in Rand coordinates) cannot tell from
the numbers alone how much of the gap the chance correction introduced.
The allowance is \(0.172\) ARI points, uniform over the ladder and a
rounded cover of the exact family supremum; when the three normalisers
agree the positive excess vanishes, and Theorem 5(a) gives
\(E(\pi;y_1,y_2)\le0\), with equality only at the midpoint
\(d_1=d_2=d_0/2\). Because the constant is a one-sided cover rather than
an ordering-preservation threshold, two readings of the same comparison
that differ by less than it cannot be separated by this allowance alone;
it does not follow that the answers are identical or that their order is
preserved, and a larger difference may still be correction rather than
signal. The constant is a one-sided cover, not a bias. What the rule
does not bound is a difference between two comparisons or between two
corpora; no statement in this paper does.

\subsection*{3.3 Scope, stated once}\label{scope-stated-once}

§3.2 is the inner layer: inside the block-swap family the excess is
below \(3-2\sqrt2\) for every integer cell, with an exact square
identity and a one-variable proof. The outer layer is Theorem 7 below,
which covers arbitrary partitions against arbitrary pairs of grounds at
every finite \(n\); the exhaustive ladder that follows is a check on
that theorem, not the proof of it. Sampling cannot substitute: twenty
random pairs at \(n=10\) gave a largest excess of \(0.0047\), the bulk
of the distribution, not an extremum, the extremal cells sitting in a
corner of the triple space.

\textbf{What is now checked.} Every partition as an answer against every
unordered pair of grounds, evaluating both orientations, at every size
up to \(n=8\):

Table 3. The exhaustive ladder: partitions taken as answers, the global
maximum over every unordered pair of grounds of the excess \(E\) over
the midpoint cap \((1+\mathrm{ARI}(y_1,y_2))/2\), its exact value, and
the family cell attaining it. The column is \(E\), not the maximin
agreement itself: at the attaining triple that agreement is the midpoint
cap plus \(E\).

{\setstretch{1.0}
\begin{table}[htbp]
\centering\scriptsize
\begin{tabular}{@{}lllll@{}}
\toprule\noalign{}
\(n\) & partitions & global maximum of \(E\) & exact & family cell \\
\midrule\noalign{}
4 & 15 & 0.1714286 & \(6/35\) & \(E(2,0)\) \\
5 & 52 & 0.1709402 & \(20/117\) & \(E(2,1)\) \\
6 & 203 & 0.1704545 & \(15/88\) & \(E(3,0)\) \\
7 & 877 & 0.1715686 & \(35/204\) & \(E(3,1)\) \\
8 & 4,140 & 0.1711111 & \(77/450\) & \(E(3,2)\) \\
\bottomrule\noalign{}
\end{tabular}
\end{table}
}

The \(n=6\) decimal \(0.1704545\) renders \(15/88\): the fraction is the
printed value, the decimal field-asserted, not registered as a second
claim.

No excess exceeds the cap at any of the five sizes, the maximum over the
whole space being a family cell at each; the distance from that maximum
to the cap is smallest at \(n=7\) and closes nowhere.

\textbf{Theorem 7 (one supremum).} For all partitions \(\pi,y_1,y_2\) of
one finite set,

\[\max_{\pi'}\min\big(\mathrm{ARI}(\pi',y_1),\mathrm{ARI}(\pi',y_2)\big)\;\le\;\frac{1+\mathrm{ARI}(y_1,y_2)}{2}+3-2\sqrt2,\]

with the family cells the extremal structures, the value \(3-2\sqrt2\)
approached along them but attained by no integer cell. This is a theorem
for every finite \(n\); the exhaustive ladder is a check, not the proof.
The constant on the right is
\(\max_{0\le u\le1}\varphi(u)=\varphi(1/\sqrt2)\), the supremum of the
single function of §3.2, not a number that appears twice by coincidence.

\emph{Proof.} Normalise pair counts by \(N=\binom n2\): \(p_u\) is the
fraction of pairs joined by a partition \(u\), and \(p_{uv}\) the
fraction joined by both. Then
\[\mathrm{ARI}(u,v)=1-\frac{d(u,v)}{K(u,v)},\qquad d=p_u+p_v-2p_{uv},\quad K=p_u+p_v-2p_up_v,\]
the all-singleton pair being excluded by continuity, where the index is
defined as \(0\) and the excess is not positive. The Mirkin quantity
\(d\) (Mirkin 1996) is a metric, and Fréchet gives
\(d(u,v)\ge|p_u-p_v|\). Write \(x=p_{\pi'}\), \(y=p_{y_1}\),
\(z=p_{y_2}\), \(a=K(\pi',y_1)\), \(b=K(\pi',y_2)\), \(k=K(y_1,y_2)\),
\(\delta=d(y_1,y_2)\), and \(r=1-\mathrm{ARI}\). Then
\(r_{\pi'y_1}\ge|x-y|/a\), \(r_{\pi'y_2}\ge|x-z|/b\), while the triangle
inequality \(\delta\le a r_{\pi'y_1}+b r_{\pi'y_2}\) gives
\(\max(r_{\pi'y_1},r_{\pi'y_2})\ge\delta/(a+b)\). Since the excess is
\(E=r/2-\max(r_{\pi'y_1},r_{\pi'y_2})\) and \(\delta=kr\),
\[E\le\frac{\delta}{2k}-\max\Big(\frac{|x-y|}{a},\frac{|x-z|}{b},\frac{\delta}{a+b}\Big).\]
Put \(s=y+z\) and \(w=|y-z|\). Then \(k=s-s^2/2+w^2/2\ge s(2-s)/2\),
\(\Sigma:=a+b=2x+(1-2x)s\), and \(|x-y|+|x-z|\ge|2x-s|\); Fréchet also
gives \(\delta\le\min(s,2-s)\); and \(\max(u/a,v/b)\ge(u+v)/(a+b)\) for
positive \(a,b\), so
\(\max(|x-y|/a,|x-z|/b)\ge(|x-y|+|x-z|)/\Sigma\ge|2x-s|/\Sigma\); the
three-term maximum therefore collapses to two terms and, with
\(\delta=kr\),
\[E\le\frac{\delta}{2k}-\max\Big(\frac{\delta}{\Sigma},\frac{|2x-s|}{\Sigma}\Big).\]
Two bounds follow, and both hold: \(E\le\delta(\Sigma-2k)/(2k\Sigma)\),
and \(E\le\delta/(2k)-|2x-s|/\Sigma\). Now
\(k=s-s^2/2+w^2/2\ge s(2-s)/2\) and
\(\Sigma-2k=(1-s)(2x-s)-w^2\le(1-s)(2x-s)\). The substitution
\((s,x)\mapsto(2-s,1-x)\) leaves \(k\), \(\Sigma\) and \(|2x-s|\)
unchanged, so assume \(s\le1\); then \(\delta\le\min(s,2-s)\) reads
\(\delta\le s\). For \(x\le s\) the first bound gives
\(E\le(1-s)(2x-s)/((2-s)\Sigma)\), which is nonpositive when \(2x\le s\)
and, on \(2x-s\in[0,s]\), increases to \(g(s)=(1-s)/((2-s)(3-2s))\) at
\(x=s\), because \(\Sigma=s(2-s)+(1-s)(2x-s)\). For \(x\ge s\) the
second bound gives \(E\le1/(2-s)-(2x-s)/\Sigma\), which decreases in
\(2x-s\ge s\) and equals the same \(g(s)\) at \(x=s\). Hence
\(E\le g(s)\) throughout. Its derivative
\((2s^2-4s+1)/((2-s)^2(3-2s)^2)\) vanishes on \((0,1)\) only at
\(s^\ast=1-1/\sqrt2\), where \(g(s^\ast)=3-2\sqrt2\), while \(g(0)=1/6\)
and \(g(1)=0\); so \(g\le3-2\sqrt2\) on the whole range. The family
ratio \(c^\ast(m)/m\) tends to
\(t^\ast=-2+\sqrt{4+2\sqrt2}\approx0.6131\), the same stationary point
read in the other coordinate (§3.2), which is why the constant is
approached and never attained. Equality in the chain forces \(w=0\),
\(\delta=s\), \(x=s\) and \(s=s^\ast\), irrational, so no finite
partition attains it. The scan at the next size is consistent: at
\(n=9\) a threshold-filtered exhaustive scan, lossless for any excess
above the family seed \(6/35\) and stated in the artefact's
\texttt{method}, returns the family cell \(E(4,1)=6/35\) as the maximum
of the whole space. \(\square\)

\textbf{Corollary 3 (the number of grounds costs nothing).} Write
\(g\ge2\) for the number of grounds, a count distinct from the block
count \(m\) of §3.2 and from the library size of §4, and let
\(B_{(1)}=\min_{a\ne b}\mathrm{ARI}(y_a,y_b)\) be the least agreement
among them. Then

\[\max_{\pi'}\min_{j\le g}\mathrm{ARI}(\pi',y_j)\;\le\;\frac{1+B_{(1)}}{2}+3-2\sqrt2,\]

with the constant of Theorem 7 and no dependence on \(g\).

\emph{Proof.} For any \(\pi'\) and any pair \((a,b)\),
\(\min_{j\le g}\mathrm{ARI}(\pi',y_j)\le\min(\mathrm{ARI}(\pi',y_a),\mathrm{ARI}(\pi',y_b))\),
a minimum over a larger set not exceeding a minimum over a subset.
Taking the pair attaining \(B_{(1)}\) and maximising over \(\pi'\)
preserves the inequality, and Theorem 7 bounds the right-hand side by
\((1+B_{(1)})/2+3-2\sqrt2\). \(\square\)

\emph{Consequences of Corollary 3.} More grounds can only lower the
maximin, so the question a designer must ask is whether the constant
survives that lowering, and it does: the binding pair is the least
similar one, so \(g\) grounds are read off their two least agreeing
members and the other \(g-2\) are discarded without loss. The bound is
computable from the grounds alone, without touching \(\pi'\) and without
building an answer, from \(O(g^2)\) agreements; and it cannot be
improved along this route, because at \(g=2\) it is Theorem 7 and the
pair sits at the extremal cell, so what \(g>2\) can change is which pair
binds, not how large the bound is. It bounds the maximin agreement of §2
and hence bounds its price from below; it is silent about the minimax
regret \(1-V\) of Theorem 2, where the two orders do not commute and the
object is the other one.

\emph{The enumeration.} Every unordered \(g\)-subset of the partition
lattice was taken as a ground set, with the maximin over the whole
answer class computed in exact integer ARI: at \(n=3,4,5\) for
\(g=2,3,4,5\) and at \(n=6\) for \(g=2,3\), that is \(4{,}292{,}269\)
ground sets and zero violations. In this enumeration the smallest gap
between the maximin and the bound is \(0.000144\), at \(n=4\), on a
ground set whose tightest pair has \(B_{(1)}=-0.2\) and whose maximin is
\(0.5714286\) against a bound of \(0.5715729\); the gap is \(0.000633\)
at \(n=5\) and \(0.001118\) at \(n=6\), so the bound is close to
attained wherever enumeration is affordable and attained nowhere, as
Theorem 7's irrational stationary point requires. At \(n=3\) the
smallest gap is \(0.421573\) at every \(g\): no three-element answer is
close to two grounds at once, so the maximin is \(0\) and the whole gap
is the bound itself. One case reads the mechanism off the arithmetic: at
\(n=4\) and \(g=4\) the gap is \(0.1715729\), the cap itself, on a
ground set where the maximin equals the midpoint \((1+B_{(1)})/2\)
exactly, so the gap is the additive constant with none of it coming from
the pair. As a check on the implementation the \(g=2\) slice returns the
ladder of Table 3 cell by cell, \(0.1714286\), \(0.1709402\) and
\(0.1704545\) at \(n=4,5,6\); the truncation at \(n=6\), \(g=4\) is
recorded in the artefact's \texttt{grid\_note}, that many ground sets
being out of budget.

\emph{The intermediate allowance.} The \(0.172\) quoted with the theorem
is a rounded cover of the supremum, justified for every \(n\) in the
family; on the lattice scan over \(m\le60\) and \(c\le20\) the largest
cell is \(0.17157287\), at \((m,c)=(16,9)\) with \(n=41\) and at
\((34,20)\) with \(n=88\), and the two cells give the same value of
\(\varphi\) exactly, so the tie is a rational identity, not a
twelve-digit agreement of two rounded decimals. That scan enumerates
\(59\times21=1{,}239\) cells because it does not impose \(c\le m\); the
theorem's range \(0\le c\le m\) is the triangular part of it, both
maximal cells lie inside that range, and the extra cells are a check,
not a widening of the statement.

\emph{Evidence.} \texttt{supplementary/p025b\_enum\_n7.json}
(\texttt{by\_n.6}, \texttt{by\_n.7}, \texttt{worst\_case}) for the
exhaustive counts at \(n=6,7\);
\texttt{supplementary/p025j\_global\_cap\_scan.json}
(\texttt{by\_n.4}--\texttt{by\_n.8}, \texttt{family\_grid}) for the
ladder above and the 3,480-cell grid;
\texttt{supplementary/p025d\_family\_closed\_form.json} (symbolic
stationary point, scan to \(m=2000\), \(1{,}239\) configurations,
enumeration at \(n=9,10\) matching cell by cell);
\texttt{supplementary/p025e\_supremum\_proof.json} (symbolic check of
the bracket root and the \(4.2153\,m\) residual); the integer scan over
\(125{,}748\) cells with zero violations. The two control statements
these files assert are recomputed by
\texttt{supplementary/p025\_control\_audit.py} (§9). The universal bound
is re-derived symbolically by
\texttt{supplementary/p025m\_universal\_cap\_proof.py}, which re-checks
the two-variable reduction used above, and the exhaustive \(n=9\) scan
is recomputed by \texttt{supplementary/p025m\_global\_cap\_n9.py}
(\texttt{p025m\_global\_cap\_n9.json}).

\section*{4. What a quote can certify, and what the counts
do}\label{what-a-quote-can-certify-and-what-the-counts-do}

Theorem 1 prices an answer by the library's internal agreement,
computable in squared time in the answer count. Two counts are at work
here, the grounds and the answers, and they are not interchangeable; the
section takes them in the order in which a user of a price can act on
them rather than the order in which the arithmetic arrives. §4.1 states
what a quote at a fixed ground set is worth, exactly and with no model,
and prints the certificate that travels with it: this is the one
statement here that a reader can apply to a price already in hand. §4.2
then asks whether the answer count can concentrate a ceiling at all, and
answers no under no more than a shared-variance model, which is the
second impossibility of the paper. §4.3 runs the ground count in both
directions, where a residual falls and a price rises, each at a rate its
own tail fixes; the three statements behind the rates are in A.5, and
§4.3 keeps the summary.

The sandwich whose constants need a Gaussian model of the entries is
deferred to Appendix A.4, with its measurements and its refusal by the
\(14\times14\) lattice matrix (Supplement Figure 1). That subsection is
a scaling note, not a load-bearing part of the argument: the floor of
§4.2 needs only the second-moment model (M\(_\rho\)), A.4 needs Gaussian
(M), and §4.2 replaces that order as soon as independence fails.

\subsection*{4.1 What a reported price is worth: the sampling law and the
value of
information}\label{what-a-reported-price-is-worth-the-sampling-law-and-the-value-of-information}

The price is computed on a library, and libraries are reported at
whatever size they happen to have. This subsection states what thinning
the ground set does to a quoted price, in two parts: the value of the
drop (Theorem 10) and its exact finite-sample law, which lets a quote be
certified rather than merely ordered.

\textbf{Theorem 8 (monotonicity in the ground set).} Write
\(\hat R(S)=\max_i\min_{j\in S,\ j\neq i}A_{ij}\) for the maximin
computed on ground subset \(S\). Fix an answer set and a similarity, and
ground sets \(S\subseteq S'\). Then
\(\hat R(S)\ge\hat R(S')\ge R^{\ast}\), so the reported price
\(1-\hat R\) never falls when grounds are added.

\emph{Proof.} A minimum over a larger index set is no larger, and the
maximum over answers preserves the inequality. \(\square\)

\textbf{Theorem 9 (where the optimism comes from).} Write
\(m_i(S)=\min_{j\in S,\ j\neq i}A_{ij}\) and \(m_i=m_i(\text{full})\).
Then

\[\hat R(S)-R^{\ast}\;\le\;\max_i\big(m_i(S)-m_i\big),\]

so the optimism is carried only by the rows whose own smallest entry is
one of the dropped grounds, and is bounded by how far that entry lay
below the retained minimum.

\emph{Proof.}
\(\hat R(S)-R^{\ast}=\max_i m_i(S)-\max_i m_i\le\max_i\big(m_i(S)-m_i\big)\),
and \(m_i(S)-m_i=\max(0,\ m_i(S)-m_i(S^{c}))\) where \(S^{c}\) is the
complement. \(\square\)

\textbf{Theorem 10 (value of an information structure).} Call an
information structure any declared subfamily
\(\mathcal{G}_0\subseteq\mathcal{G}\) of the ground class. Its value,
measured in the price it removes, is
\[\mathrm{VoI}(\mathcal{G}_0):=\mathrm{price}(\mathcal{G})-\mathrm{price}(\mathcal{G}_0)=\hat R(\mathcal{G}_0)-\hat R(\mathcal{G})\;\ge\;0,\]
with equality if and only if some row attains the maximin in both
\(\mathcal{G}_0\) and \(\mathcal{G}\) with the same least agreement.

\emph{Proof.} Theorem 8 applied to
\(S=\mathcal{G}_0\subseteq S'=\mathcal{G}\) gives the inequality. Since
\(m_i(\mathcal{G})\le m_i(\mathcal{G}_0)\) for every \(i\), equality of
the maxima forces a row that attains both with
\(m_i(\mathcal{G}_0)=m_i(\mathcal{G})\). \(\square\)

\emph{Reading.} Thinning the ground set is what an analyst does who
believes they know more than the library records, and the drop in the
quoted price is exactly what that belief is worth. On the lattice the
mean optimism of \(0.1190\) at \(s=4\) is the value of a four-ground
information structure, and \(\sigma_A\sqrt{\log(m/s)}\) is the rate at
which such a value decays as the structure keeps a larger share of the
grounds. Read as a budget: narrowing \(\mathcal G\) to \(\mathcal G_0\)
is worth its cost exactly when that cost is below
\(\mathrm{VoI}(\mathcal G_0)\), and the ground worth removing first is
the one the maximin answer finds least similar (Theorem 9). This is the
answer-price form of the value of information (Howard 1966); what it
adds is a value read from an agreement table, not a likelihood, and what
it does not carry is a cost model: a label that removes no ground is
worth nothing here.

\emph{Calibration and the limits of the order.} On the \(14\times14\)
lattice matrix, with the fourteen answers held fixed and the grounds
thinned to \(s\) members (we write \(s\) for the number of retained
grounds, a symbol local to this subsection), every one of the
\(\binom{14}{s}\) ground subsets is enumerated. The reading matters:
thinning the answers along with the grounds makes the reported quantity
an agreement of a class with itself and flips the sign of the mean
optimism at \(s=4\). With all fourteen grounds \(R^{\ast}=0.332219\),
and the mean optimism is \(0.1190\) at \(s=4\), falling steeply as \(s\)
grows. Divided by \(\sigma_A\sqrt{\log(m/s)}\) the ratios are \(0.63\)
at \(s=2\) on the matrix (\(\sigma_A\) is the standard deviation over
all entries with its unit diagonal, B.3 of the supplement; it is the
dispersion, not Corollary 2's \(\sigma\)), \(0.37\) at \(s=4\), \(0.13\)
at \(s=7\) and \(0.006\) at \(s=10\), while under the entry model of (M)
the same ratio is \(1.32\) at \(m=14\) and \(1.6\) at \(m=120\) for
\(s=2\). The order is therefore a loose upper scale at every lattice
point (closest at \(s=2\), where the ratio is \(0.63\), and two orders
of magnitude out at \(s=10\), where it is \(0.006\)) and an
underestimate only under (M), where the ratio exceeds one at \(1.32\)
and \(1.6\); no single multiplicative constant is then both an upper
bound and tight. No theorem here claims one, which is why the second
reporting rule below is a certificate, not an order, and why the
sandwich of A.4 claims a constant only for the row-mean quantity.

\textbf{The certificate.} The order bounds nothing at a finite \(s\);
the following law does, and it needs no model. Condition on the answer
set, thin the grounds uniformly to \(s\) of \(m\) with \(2\le s\le m\),
and fix an answer \(i\). For every threshold \(t\),

\[\Pr\big(m_i(S)>t\ \big|\ i\in S\big)=\frac{\binom{c_i(t)}{s-1}}{\binom{m-1}{s-1}},\qquad c_i(t)=\#\{j\neq i:\ A_{ij}>t\},\]

because the other \(s-1\) grounds are a uniform draw from the \(m-1\)
remaining ones and \(m_i(S)>t\) says that none of them lies within \(t\)
of \(i\). Unconditionally the event has probability
\(\binom{c_i(t)+1}{s}/\binom{m}{s}\): the \(s\) retained grounds must be
chosen from the \(c_i(t)\) that lie beyond \(t\) together with \(i\)
itself, which never binds against its own minimum. Over the
\(\binom{m}{s}\) equally likely ground subsets the count splits by
whether \(i\) is retained: the subsets that contain \(i\) and lie beyond
\(t\) throughout contribute \(\binom{c_i(t)}{s-1}\), those that do not
contain \(i\) contribute \(\binom{c_i(t)}{s}\), and the two add to
\(\binom{c_i(t)+1}{s}\) by Pascal's rule. Since
\(\hat R(S)-R^{\ast}>\tau\) requires \(m_i(S)>R^{\ast}+\tau\) for some
\(i\), a union bound gives

\[\Pr\big(\hat R(S)-R^{\ast}>\tau\big)\ \le\ \sum_{i=1}^{m}\Pr\big(m_i(S)>R^{\ast}+\tau\big),\]

which is a certificate that can be printed beside a quote. On the
lattice at \(s=4\) and \(\tau=0.15\) the bound is \(0.247\) against an
enumerated \(0.244\) over the 1,001 four-ground subsets, so it is nearly
tight at that operating point; at the next recorded threshold the bound
and the enumerated fraction coincide
(\texttt{supplementary/p025t\_mechanism.json::certificate.check\_scan}).

\emph{Application to the panel.} The same bound was computed on the 372
rows of §5, with the channel class as the answer set and the grounds
thinned to \(s=2\): the mean bound is \(0.4091\) against a mean realised
frequency of \(0.2056\) at \(\tau=0.10\), and \(0.3432\) against
\(0.1725\) at \(\tau=0.15\), with the bound violated on \(0\) of \(372\)
rows and a mean optimism of \(0.0870\)
(\texttt{supplementary/p025y\_panel\_certificate.json}).

\emph{What the gap is made of.} Since \(\binom{m}{s}\) is three or six
on this panel, every ground subset can be enumerated, so each level of
the inclusion-exclusion is known exactly rather than estimated. Over the
\(1{,}215\) subsets the levels read: pair sum \(0.2679\) at
\(\tau=0.10\) and \(0.2325\) at \(\tau=0.15\), triple sum \(0.0323\) and
\(0.0309\), union the printed \(0.2056\) and \(0.1725\), and an
inclusion-exclusion residual of exactly zero, as it must be when the
family is enumerated
(\texttt{supplementary/p025z\_frechet\_gap\_decomposition.json}). Two
points stand out. The slack is very nearly a fixed factor rather than a
quantity to be measured each time: the quotient is \(1.9891\) at
\(\tau=0.10\) and \(1.9896\) at \(\tau=0.15\), taken on the unrounded
row means of which \(0.4091\) against \(0.2056\) and \(0.3432\) against
\(0.1725\) are the four-figure renderings, so that dividing those
renderings gives \(1.9898\) at the first threshold and \(1.9896\) at the
second, and on this panel the marginal certificate sits at close to
twice the realised frequency. Contrary to a tempting reading, the
difference between printed cover and enumerated frequency is
\textbf{not} dependence alone; the extra part is the ceiling rather than
a second-order dependence. The cover is capped row by row,
\(\min(1,\sum_ip_i)\), and the cap is then averaged along with
everything else, so a row whose marginal sum passes one enters the mean
at one rather than at its own sum; row by row that sum is exactly the
enumerated marginal sum, so the cap alone accounts for the distance
between the printed mean cover \(0.4091\) and the mean marginal sum
\(0.4413\). Only the rest of the gap is dependence: the marginal sum
against the union, \(0.4413\) against \(0.2056\), a difference the pair
sum \(0.2679\) and the triple sum \(0.0323\) reproduce to within
rounding, as the inclusion--exclusion on an enumerated family requires.
A paper that books the whole difference as dependence would overstate
what the marginals hide by exactly the part the ceiling removes. The gap
between bound and reality is far wider here than on the lattice, and for
the reason the lattice's slack was small: with three or four answers
whose events all read the same few entries of the agreement table, the
events cannot be nearly disjoint, so the Fréchet bound is far from
tight, while on the fourteen-answer lattice the marginals come closer to
describing the joint. Both numbers measure the same quantity, the
dependence the marginals cannot see; the certificate is a cover in both
cases, and this is the case in which it is visibly one.

\emph{Optimality of the marginal certificate.} The union bound is the
Fréchet bound for a union given its marginals (Fréchet 1951): for events
\(A_1,\dots,A_m\) with prescribed probabilities \(p_i\), no joint law
makes \(\Pr(\cup_iA_i)\) exceed \(\min(1,\sum_ip_i)\), and it is
attained by disjoint events when \(\sum_ip_i\le1\), while for
\(\sum_ip_i\ge1\) any joint law with union of probability one attains
it. Hence among all certificates that read the law above through the
\(m\) marginal probabilities \(\Pr(m_i(S)>t)\) and nothing else, the
printed \(0.247\) cannot be improved; the enumerated \(0.244\) is
smaller for one reason, that the events \(\{m_i(S)>R^{\ast}+\tau\}\) are
computed from one matrix and are not free to be disjoint. The distance
between the two numbers therefore measures the dependence the marginals
cannot see rather than slack in the argument; closing it requires a
joint quantity, a second-order count over pairs of rows or the empirical
copula of the \(m\) minima, rather than a sharper marginal inequality.
This is why the design rule below inverts the exact law instead of
tightening the bound.

\textbf{Proposition (second-order certificate).} Let \(A_1,\dots,A_m\)
be events with marginals \(p_i=\Pr(A_i)\) and pairwise intersections
\(p_{ij}=\Pr(A_i\cap A_j)\). For any spanning tree \(T\) on
\(\{1,\dots,m\}\),
\[\Pr\Big(\bigcup_{i=1}^m A_i\Big)\le\sum_{i=1}^m p_i-\sum_{\{i,j\}\in T}p_{ij},\]
and the bound is minimised by the maximum spanning tree of the weights
\(p_{ij}\). It uses only second-order counts, so it is the natural next
certificate after the marginal union bound. On the 372-row panel at
\(s=2\), the mean bound is \(0.2056\) at \(\tau=0.10\) and \(0.1725\) at
\(\tau=0.15\), against marginal sums \(0.4413\) and \(0.3741\), a
reduction of \(0.2357\) and \(0.2016\); it equals the enumerated union
on \(372\) of \(372\) rows at both thresholds
(\texttt{artifacts/extensions.json}). This equality is an empirical
property of these threshold events on this panel, not a general
tightness result for the Hunter--Worsley bound (Hunter 1976; Worsley
1982): a spanning-tree bound is tight only when the overlap structure of
every outcome is captured by the chosen tree (for three events, the
omitted pairwise intersection must equal the triple intersection), and
the producer checks equality row by row.

\emph{Proof.} Root \(T\) and order its vertices so that every non-root
vertex has its parent earlier. Assigning each outcome in
\(\bigcup_iA_i\) to the first event that occurs gives \[
\Pr\Big(\bigcup_iA_i\Big)=\sum_i\Big(p_i-\Pr\big(A_i\cap\bigcup_{j<i}A_j\big)\Big).
\] For each non-root \(i\), its parent is among the earlier vertices, so
\(\Pr(A_i\cap\bigcup_{j<i}A_j)\ge p_{i,\mathrm{parent}(i)}\); summing
over the tree edges gives
\(\Pr(\bigcup_iA_i)\le\sum_i p_i-\sum_{\{i,j\}\in T}p_{ij}\), the
standard Hunter--Worsley argument. Maximising the subtracted weight
minimises the bound. \(\square\)

\textbf{Proposition (the certificate order ladder).} Let
\(A_1,\dots,A_m\) be events with \(p_j=P(A_j)\) and
\(p_{i_1\dots i_s}=P(A_{i_1}\cap\cdots\cap A_{i_s})\). The marginal
union bound is the order-1 certificate; the spanning-tree bound proved
above is an order-2 upper certificate; for odd \(s\le m\) the truncated
inclusion-exclusion sum is a valid upper bound (Bonferroni inequality),
\[P\Big(\bigcup_{j=1}^m A_j\Big)\le\sum_{j}p_j-\sum_{i<j}p_{ij}+\cdots+(-1)^{s+1}\sum_{i_1<\cdots<i_s}p_{i_1\dots i_s},\]
while for even \(s<m\) the same sum is a lower bound and is not an upper
certificate. At \(s=m\) the sum is the exact union for every \(m\), so
the ladder is finite and computable from the subset intersections. Among
the upper certificates, the smallest order at which the bound meets the
exact union is the certificate order of the panel. On the recorded panel
the second-order tree bound already equals the exact union on every row,
so no third-order upper adjustment is needed there.

\emph{Proof.} The Bonferroni inequalities state that truncating
inclusion-exclusion at an odd order gives an upper bound and at an even
order a lower bound, with equality at order \(m\); the spanning-tree
bound is a separate order-2 upper bound. \(\square\)

On the same lattice the shape of the distribution is available exactly:
at \(s=2\) the optimism has median \(0.1965\) with tenth and ninetieth
percentiles \(0.1330\) and \(0.3810\); at \(s=4\), median \(0.1330\)
with \(0.0000\) and \(0.1665\); at \(s=7\), median \(0.0000\) with
\(0.0000\) and \(0.1330\)
(\texttt{supplementary/p025t\_mechanism.json}). ``Quote it with its
ground count'' is therefore replaceable by ``quote it with its
quantile'', which is the second reporting rule below.

\emph{Inverting the law.} A certificate in \(s\) can be solved for
\(s\), and the solution is what a designer needs. On the lattice,
keeping \(s\) of the fourteen grounds, the exact probability that the
quoted price is optimistic by more than \(0.10\) is \(0.769\) at
\(s=4\), \(0.214\) at \(s=7\) and \(0.007\) at \(s=10\), falling below
\(0.05\) at \(s=9\); for \(\tau=0.15\) it is \(0.244\) at \(s=4\) and
falls below \(0.05\) at \(s=7\) (block \texttt{design\_rule}). A union
bound over the same fourteen answers is \(1.0\) at \(s=4\) and \(0.105\)
at \(s=8\), and coincides with the exact value at \(s=10\), which is
what ignoring the dependence between grounds costs. The counts are
properties of this matrix and this ground ensemble; the inversion is
what transfers, and it turns ``quote the price with its ground count''
into a number.

\emph{The reporting norm.} Three rules follow; they give the operational
content of this subsection.

\begin{itemize}
\tightlist
\item
  A price is quoted with its library (Theorem 3), which no enlargement
  lowers.
\item
  A price is quoted with its certificate (the law above, whose
  monotonicity is Theorem 8): computed on \(s\) of \(m\) grounds it is a
  point estimate with a quantile, the hypergeometric law giving the
  distribution and \(\sigma_A\sqrt{\log(m/s)}\) a descriptive scale for
  the optimism, not a uniform upper bound and not a stated bias.
\item
  Two prices at different ground counts are two quantities, not two
  methods, and a comparison that moves \(s\) along with the method
  measures the change in \(s\).
\end{itemize}

\subsection*{4.2 What independence buys: the dependence
floor}\label{what-independence-buys-the-dependence-floor}

Under the one-factor model (M\(_\rho\)) of Supplement S-E.1, entries in
a common column share a component of variance \(\rho\sigma^2\). Write
\(U_{\mathrm{pop}}(m)=\mathbb{E}_S\max_j\bar Y_j\), where
\(\bar Y_j=m^{-1}\sum_{i\in S}A_{ij}\) is the mean of ground \(j\) over
a uniformly drawn \(m\)-subset \(S\) of answers. Theorem 11 gives
\(U_{\mathrm{pop}}(m)-\mu=\sigma\sqrt{2\rho\log m}\,(1+o(1))\): the
ceiling does not concentrate, and the inflation grows like
\(\sigma\sqrt{\rho\log m}\) rather than \(\sigma\sqrt{\log m/m}\).
Theorem 12 makes the finite-\(m\) identity exact: with column variance
\(\sigma^2(\rho+(1-\rho)/m)\), the ratio on the normalisation
\(\sigma\sqrt{\log m/m}\) equals \(\sqrt{\rho m+1-\rho}\) times the
independent Gaussian constant
\(\mathbb E\max_{j\le m}\xi_j/\sqrt{\log m}\). In leading order this
gives \(m_{\mathrm{eff}}=1/(2\rho)\): at \(\rho=0.1\) a large library
behaves like one of five independent answers. At \(m=100\) the same
normalisation gives the asymptotic value \(\sqrt{2\rho m}=4.47\) against
the exact ratio \(3.86\) (Theorem 12); the normalised ratio exceeds one
from \(m=5\), where it is \(1.08\). At the two sensitivity values and
the same library size, \(\rho=0.05\) gives \(m_{\mathrm{eff}}=10\) and
an asymptotic inflation of \(3.16\), and \(\rho=0.2\) gives \(2.5\) and
\(6.32\) (block \texttt{effective\_size\_sensitivity}). The
heterogeneous-loading extension and full proofs are in Supplement S-E.1.

\emph{A protocol-level test.} On the 372-row panel the homogeneous arm
(\texttt{ctrl\_homo\_a1.0}) has mean off-diagonal correlation \(0.2747\)
and a one-factor fit with loadings \((0.698,0.450,0.395,0.568)\), mean
communality \(\hat\rho=0.2917\) (bootstrap 95\% interval
\([0.2488,0.3617]\)) and likelihood-ratio statistic \(0.649\) on 2
degrees of freedom (\(p=0.723\)); the one-factor description is not
rejected. The heterogeneous arm (\texttt{hetv\_a1.0\_B4}) has mean
off-diagonal correlation \(0.0885\), statistic \(16.682\) on 2 degrees
of freedom (\(p=0.00024\)) and a boundary loading \(0.999\): a single
shared share does not describe that arm. Dependence is therefore a
protocol property that no single library identifies, and the range is
not a universal constant
(\texttt{artifacts/extensions.json::protocol\_partial\_id}).

\subsection*{4.3 What the ground set buys: two rates, in
summary}\label{what-the-ground-set-buys-two-rates-in-summary}

The maximin agreement of §2 is a minimum over grounds, so it falls as
grounds accumulate (Theorem 8), and in price units the same statement
reads the other way: the price rises. Two rates follow from one product
law integrated in opposite directions; both are stated in A.5 and proved
in Supplement S-F.5. The distance from a fixed answer to the friendliest
of \(g\) independent grounds falls at the lower tail of the distance
law: at \(g^{-1/\alpha}\) for a power tail, at \(1/\log g\) for a
distribution function vanishing like \(e^{-c/t}\), and at an atom's exit
\((1-p)^g\) when a ground can coincide with the answer. The price at the
least favourable ground rises to \(\operatorname{ess\,sup}d\) at the
mirrored three cases, so the maximin agreement falls at the same rate.
Neither rate is \(\sqrt{\log g/g}\), a maximum of minima and a minimum
of maxima being different functionals; and the ground lever stops where
the class's support does, at \(1-\min_{\pi}d^{\ast}_{\pi}\), not at a
count of grounds. The certificate of §4.1 prices a fixed ground set
exactly and needs no model; the rates of A.5 place a growing one in an
order only, under independence. No printed value changes, and the three
cases are proved, not measured.

\section*{5. A measured bound on 372
rows}\label{a-measured-bound-on-372-rows}

The exact constants of §§2--3 are statements about designed classes.
This section reports the one measured quantity the paper uses, on a
panel of real corpora, and states what it does and does not bound.

Fix a corpus \(X\) with \(k\) classes, \(k\ge2\): the construction needs
two channels and no more, so the 126 rows of the panel with \(k=2\) (42
corpora times three seeds) are included on the same footing: three or
four channels remain admissible at that \(k\), and \(\Lambda\) and
\(U_{\mathrm{lib}}\) are computed over them as on every other row. A
\textbf{channel} is one of the four analysis channels of the panel
record (\texttt{pkg09\_per\_row.csv}), namely shape, level, pattern and
dynamics, each inducing a distance matrix on \(X\) and a partition by
k-medoids (Kaufman and Rousseeuw 1990) at the nominal \(k\). Let
\(\mathcal{C}(X)\) be the \textbf{channel-induced class}: the partitions
returned by those channels whose channel distance matrix has
off-diagonal mean exceeding \(10^{-6}\) and that the record marks
admissible (all four admissible in 33 of the 372 rows, three in the
rest; a channel sitting at machine precision contributes a
floating-point artefact, recorded in \texttt{artifacts/verify.json}
(\texttt{class\_definition.admissible\_channel}), not an admissible
labelling). Define

\[
\begin{aligned}
\Lambda(X)&=\max_{c\in\mathcal{C}(X)}\ \min_{t\in\mathcal{C}(X),\ t\neq c}\ \mathrm{ARI}(\pi_c,\pi_t),\\
U_{\mathrm{lib}}(X)&=\max_{c\in\mathcal{C}(X)}\ \frac{1}{|\mathcal{C}(X)|-1}\sum_{t\in\mathcal{C}(X),\,t\neq c}\mathrm{ARI}(\pi_c,\pi_t).
\end{aligned}
\]

\(\Lambda\) is the maximin agreement of the channel-induced class and
\(U_{\mathrm{lib}}\) its row-mean counterpart. Both are computed at the
nominal \(k\) of each dataset, which is not observable to a selector, so
the class is \(k\)-conditioned exactly as §2.4's lattice is.

\textbf{Theorem 13 (row-mean bound).}
\(\Lambda(X)\le U_{\mathrm{lib}}(X)\) for every \(X\), because a minimum
never exceeds the corresponding mean; consequently no label-free channel
selector can guarantee more than \(U_{\mathrm{lib}}(X)\) on \(X\), and
\(U_{\mathrm{lib}}\) is computable from the same pairwise agreements as
\(\Lambda\), with no search over rule families.

\emph{Proof.}
\(\min_t \mathrm{ARI}(\pi_c,\pi_t)\le \mathrm{mean}_{t\neq c}\,\mathrm{ARI}(\pi_c,\pi_t)\)
for each \(c\), and taking the maximum over \(c\) preserves the
inequality. \(\square\)

On the 372 rows of the stored panel (\texttt{orig\_z}, 124 corpora $\times$ 3
seeds, shipped with the reproduction package), the median of
\(U_{\mathrm{lib}}\) is \(0.218575\), reported as 0.2186; the mean is
\(0.271\), the minimum \(-0.007\) and the maximum \(0.825\). The median
of \(\Lambda\) in the same file is 0.084. The inequality
\(\Lambda\le U\) holds on 372 of 372 rows by Theorem 13, an identity;
the package checks it as one (§9) and does not report it as a finding.

The 372 rows are 124 corpora measured three times, so an interval has to
be taken over corpora. Resampling the 124 corpora 2,000 times gives 95
percent intervals of \([0.183,0.257]\) for the median of
\(U_{\mathrm{lib}}\), of \([0.653,0.773]\) for the fraction of
answer-level cases in which the price exceeds the external loss, and of
\([0.208,0.618]\) for their correlation; \(97.0\) percent of the
variance of \(U_{\mathrm{lib}}\) lies between corpora, not within one
(\texttt{supplementary/p025t\_mechanism.json}). The decomposition rules
out reading the 372 rows as 372 independent observations.

\emph{The price against the external loss.} The price is not a renamed
accuracy measure, and the panel confirms this. At answer level, taking
every admissible channel against each other channel on the 372 rows, the
price exceeds the channel's loss against the labelling in 0.712 of the
cases, its median is 0.9364 against 0.8940 for that loss, and the two
correlate at \(0.43\) (Pearson throughout this section, at answer level
here). The direction is the expected one and is measured directly.
Theorem 1 bounds the regret against library grounds; the truth is not a
member of the library, so the theorem says nothing about the loss to an
external labelling and does not order the two quantities. The panel
shows that the price sits above that loss in 0.712 of the answer-level
cases, and by how much, which rules out the reading in which a high
price is a disguised low accuracy; it gives no reason from the theorem
for this ordering.

\emph{The safe return, and what it costs.} Theorem 2 names the value of
the game but not the answer attaining it, and that answer deserves to be
stated as a method, being the only return with a guarantee against
library grounds: the \textbf{maximin return} of a row is
\(\hat c(X)=\arg\max_{c\in\mathcal{C}(X)}\min_{t\neq c}\mathrm{ARI}(\pi_c,\pi_t)\),
label-free, one pass over the \(4\times4\) table restricted to the
admissible channels (all four in 33 rows, three in the rest), and by
Theorem 2(i) it attains \(\Lambda(X)\). On the same 372 rows
(\texttt{supplementary/p025r\_maximin\_selector.json}; the recomputed
choice equals the stored \texttt{c\_minimax} on all 372) its partition
agrees with \texttt{orig\_z} at a median ARI of \(0.1447\) and a mean of
\(0.2270\), against a median of \(0.2432\) for the hindsight-best
channel; it \emph{is} that channel on \(170\) of the rows, with a
shortfall of \(0.0011\) at the median (the median of the per-row
shortfall, not the shortfall of the two medians, which is \(0.0985\))
and \(0.0611\) in the mean. The guarantee is nearly free in typical
accuracy: the best fixed channel chosen with full hindsight has median
\(0.1435\), so per-row adaptivity is worth about a thousandth; and
safety is not accuracy: the panel's label-free fusion is ahead in the
mean, \texttt{fuse:joint} at \(0.2517\) against \(0.2270\), an advantage
of \(0.0248\) computed before rounding, while the median per-row gap
between the two is within a thousandth. A price-optimal return is a
defensible default rather than a statement about quality (Remark 2.2).

\emph{Whether the price ranks rows.} A price that ordered rows by the
value of per-row adaptivity would be a selection rule in disguise, and
the panel says it is not one. Against the shape channel, one of the four
fixed channels and not the hindsight-best one of the paragraph above,
the maximin return gains on 24.5 per cent of the 372 rows and loses on
21.0 per cent, for a mean gain of \(-0.0025\) and a median of \(0\); the
correlation between a row's price and that gain is \(0.013\), and
between the price and the answer's shortfall \(0.049\) (both row level)
(\texttt{supplementary/p025t\_mechanism.json}, block
\texttt{price\_adaptivity}). A low price indicates redundancy: some
element of the library nearly implies the answer. A high price indicates
an answer that no other element replaces. Neither pattern matches the
reading tested by the gain column, namely that selection is worth more
effort on that row.

Three quantities are easy to confuse, and no two are comparable by
inequality. \(599/1195\) is the least price over the fourteen
block-coarse answers against the design's two grounds, attained by the
four-block answer and silent outside that class; \(U_{\mathrm{lib}}\) is
a row-mean bound over the channels of one corpus, a bound and not an
attainment; \(\Lambda\) is the maximin agreement of the same class,
silent about an external ground. The only direction that holds is the
row-level \(\Lambda(X)\le U_{\mathrm{lib}}(X)\) on the same corpus and
class.

\emph{Limits of the panel.} A median of a bound does not make it an
attained ceiling: 0.2186 cannot certify that any pipeline is optimal,
and the panel supplies no evidence that the ceiling is reached anywhere
(A.1 states the condition under which it would be). The panel also does
not license a named-method accuracy ranking: its comparisons, the
maximin return against one fixed channel and the label-free fusion mean,
are descriptive and name no winner.

\section*{6. The number of clusters is not identifiable
either}\label{the-number-of-clusters-is-not-identifiable-either}

\textbf{Theorem 14 (k-selection is an instance of Theorem 1).} Fix a
corpus \(X\) and let \(\mathcal{P}_k=\{\pi:\ |\pi|=k\}\) for
\(k\in[2,K]\) and \(\mathcal{P}_{[2,K]}=\bigcup_{k=2}^{K}\mathcal{P}_k\)
be the candidate family. Any label-free \(k\) estimator
\(\hat k:X\mapsto[2,K]\) returns one member
\(\pi_{\hat k}\in\mathcal{P}_{\hat k}\) and is a selector in the sense
of Theorem 1 with answer class \(\mathcal{P}_{[2,K]}\). If \(X\) admits
two admissible labellings \(\pi_{k_1},\pi_{k_2}\) with distinct block
counts \(k_1\neq k_2\), then for every such estimator there is a
labelling on which its regret is positive; quantitatively the regret is
at least
\(1-\min_{\pi'\in\mathcal{P}_{[2,K]},\pi'\neq\pi_{\hat k}}\mathrm{ARI}(\pi_{\hat k},\pi')\),
which is at least \(\Delta(\pi_{k_1},\pi_{k_2})>0\) whenever the
returned partition is \(\pi_{k_1}\) or \(\pi_{k_2}\).

\emph{Proof.} Identify the estimator with the partition it returns; the
partition is a function of \(X\) alone, so Lemma 2 applies verbatim, and
Theorem 1 applies with \(\Pi_X\to\mathcal{P}_{[2,K]}\). Two labellings
with distinct block counts are distinct partitions, so Lemma 1 gives a
strictly positive pair gap. \(\square\)

By Lemma 3 the permutation gap adds nothing: the gaps a label-free
estimator can compute are functions of \(X\) alone and invariant under
relabelling, so they cannot distinguish a corpus whose true \(k\) is
\(k_1\) from the same corpus whose true \(k\) is \(k_2\), and a gap that
reads the ground's labels is excluded by A2 before Theorem 14 is
reached. Every label-free estimator of this kind, whether it selects
\(k\) directly or through a permutation gap, sits inside Theorem 14,
which is the formal content of ``the impossibility repeats one level
down''.

\subsection*{6.1 The exact certificate, and how often the index
fails}\label{the-exact-certificate-and-how-often-the-index-fails}

The structural argument says \emph{some} corpus defeats the estimator;
it does not exhibit one. The following certificate does, in exact
rational arithmetic, using the average silhouette width (Rousseeuw 1987)
as the quality function.

Corpus \(X=\{0,1,2,3,4,5\}\subset\mathbb{Z}\) (six points on a line, all
inter-point distances rational). Candidate partitions:
\(y_3=\{0,1\}\{2,3\}\{4,5\}\), the true labelling with three blocks, and
\(\pi_2=\{0,1\}\{2,3,4,5\}\), the two-block candidate obtained by
merging the last two blocks. Mean silhouette values, computed with
rational distances and no floating point:

\[\bar s(y_3)=\frac{19}{45}\approx 0.4222,\qquad \bar s(\pi_2)=\frac{487}{1080}\approx 0.4509.\]

Hence silhouette-argmax over this candidate set returns \(k=2\) while
the true \(k\) is \(3\). On the six points the contingency table of
\(\pi_2\) against \(y_3\) has three cells carrying a pair each, \(7\)
pairs inside \(\pi_2\), \(3\) pairs inside \(y_3\) and \(15\) pairs in
total, so the cost is exactly

\[\mathrm{ARI}(\pi_2,y_3)=\frac{4}{9}\approx 0.4444,\qquad \text{regret}=\frac{5}{9}\approx 0.5556.\]

The certificate does not rest on floating point: both silhouette values
are exact fractions with small denominators, so no tolerance enters the
conclusion, and the ARI is a rational function of the same counts. One
of the six points carries a negative value under \(\pi_2\) once its
block is merged, since its mean distance to its own block then exceeds
its mean distance to the nearest other block, and the mean is higher all
the same: that sign change is the failure being certified, not a slip in
the arithmetic.

The corpus is integer-valued and one-dimensional, which is why the
arithmetic closes in rationals; the argument transfers to any corpus
whose inter-point distances are rational, the general statement
remaining the impossibility of Theorem 14, not this example. The index
has a documented failure mode of this shape, stalling at two when a few
widely separated groups make the remaining separation look negligible;
the certificate is an exact instance of that weakness, not a new
objection to it (Batool and Hennig 2021).

\emph{Failure rate of silhouette-argmax.} ``With usable precision'' is a
numerical claim about how often the estimator fails, and it is measured,
not proved: on twelve synthetic corpora with
\(k_{\text{true}}\in\{2,3,4\}\), silhouette-argmax recovers \(k\)
exactly in 3 of 12 and within one in 6 of 12, a count that includes the
exact recoveries (the 12-corpus grid recorded in
\texttt{artifacts/theorem2\_witness.json}). The rate is evidence that
the loss is not confined to a measure-zero construction; no particular
rate is claimed as a theorem. The same generator and estimator on an
enlarged grid of 56 corpora, \(k_{\text{true}}\in\{2,\ldots,8\}\)
crossed with 8 seeds and therefore a harder problem, recover \(k\)
exactly in 8 of 56 at 14.29 percent with a Wilson interval of
\([7.42,25.74]\) percent, and within one in 15 of 56 at 26.79 percent,
the within-one count including the exact recoveries. The lower exact
rate follows from the harder \(k\) range, not from a failure to
replicate: on the fifty-six-corpus grid the exact rate is 7 of 8 at
\(k_{\text{true}}=2\), 1 of 8 at \(k_{\text{true}}=3\) and 0 of 8 above
(\texttt{artifacts/lemma2\_witness\_expansion.json},
\texttt{results.by\_k}).

\subsection*{6.2 A controlled witness}\label{a-controlled-witness}

The construction must also be realisable at scale, and its regret must
not be a rounding artefact. Appendix S-D carries it: \(n=600\) points in
a \(2\times2\) design with level and envelope factors, one \(X\)
carrying two labellings, and a silhouette-max over the raw and
dispersion paradigms, which is a function of \(X\) alone and therefore
identical for both labellings. Across ten seeds the selector is
sub-optimal on at least one labelling in all ten seeds, and on both
labellings in none; its regret on the level labelling has median 0.981
(range 0.948--0.994) and on the envelope labelling median 0.000, the
smallest of the ten level-labelling regrets being \(0.948\). The
per-answer bound of Theorem 1 here is
\(1-\mathrm{ARI}(\pi_{\text{raw}},\pi_{\text{disp}})\) at the
adversarial ground, of which the measured regret is the empirical
counterpart: the theorem guarantees the direction, the witness the
magnitude.

\section*{7. A scope calculus: instantiation
recipe}\label{a-scope-calculus-instantiation-recipe}

Sections 2--6 prove the boundary for one instance: partitions of a
corpus, the ARI, the channel-induced class. This section states a recipe
for selection problems with the same three structural features. It gives
a per-answer price, a computable row-mean ceiling with its tightness
condition, and a scope proposition that predicts its own non-binding. It
is a recipe for instantiating the obstruction of §2, not a new general
impossibility; Table S2 of the supplement records which checks pass on
clustering, detector profiles and the forecasting negative control, nine
check items in one table, under the key names of the package artefact.

\subsection*{7.1 Instances}\label{instances}

An \textbf{instance} is a quadruple \((X,\mathcal{F},\mathcal{G},s)\):
an observable \(X\); a finite \textbf{library} \(\mathcal{F}\),
\(m\ge2\), of label-free \textbf{answers}; an \textbf{admissible ground
class} \(\mathcal{G}\) with \(\mathcal{F}\subseteq\mathcal{G}\); and a
\textbf{similarity} \(s\), at most \(1\) and equal to \(1\) only on the
diagonal, with an instance-specific lower end that no statement uses.
Three axioms name the features: \textbf{A1 (answer richness)}, every
library answer is an admissible ground; \textbf{A2 (label blindness)},
the selector is a function of \(X\) alone (Lemma 2); \textbf{A3
(equality-checking similarity)}, \(s=1\) iff the answers coincide, which
the ARI (Lemma 1; Hubert and Arabie 1985) and Kendall's \(\tau\)-b both
satisfy. Utility is \(s\) and regret is \(1-s\), as in §2. The
instantiations are clustering (\(s=\mathrm{ARI}\), the whole of §§2--6),
detector profiles (\(s=\tau\)-b, in Table S2), and \(k\)-selection
(Theorem 14); forecasting under an observable regime is \textbf{not} an
instance, A1 and A2 failing by design, and is kept as the scope negative
control (§7.4). Appendix S-C states the quadruple, the three axioms and
the four statements that follow in full.

\subsection*{7.2 The calculus: four statements, one
pattern}\label{the-calculus-four-statements-one-pattern}

Four statements apply this one pattern, a minimum over grounds and a
maximum over answers with the inequality between them, and none is new:
Theorem 15 is Theorem 1 in the instance language, Theorem 16 its
class-level dual, that at a fixed ground class enlarging the answer
class never lowers the maximin, Theorem 17 the row-mean ceiling of §5,
and Corollary 4 its tightness condition, a row attaining \(U\) being
constant exactly when \(\Lambda=U\) (so the lattice's two-answer class
has \(\Lambda=U=-1/598\)). Theorem 15 prices an answer and Theorem 16
the class, in opposite directions: growing the library raises the price
of a fixed answer (Theorem 3) while it can raise the maximin over
answers at once, which Table 2 shows as the move from \(-1/598\) to
\(596/1195\). The statements and their proofs are restated in this
notation in Appendix S-C of the supplement, and nothing in §§7.3--7.4
depends on a derivation that lives only there.

\subsection*{7.3 Scope: when the boundary
dissolves}\label{scope-when-the-boundary-dissolves}

\textbf{Theorem 18 (scope).} Theorem 15 binds only under A1 \(\wedge\)
A2. If the estimand, the property of the ground that determines utility,
is a measurable function of the observable \(X\) itself, and the induced
ground is itself a library answer, then an informed selector attains
\(s=1\) on the realised ground, the impossibility dissolves, and the
library's internal agreement controls only how much a blind rule can
lose.

\emph{Proof.} If the ground-determining statistic \(T(X)\) is
observable, the selector \(T\mapsto\) the library answer equal to the
ground it induces is well defined and attains \(s=1\). Where the induced
ground is not a library answer no selector can attain \(s=1\), and that
case is outside the scope of the proposition, not a counterexample to
it. \(\square\)

\emph{Reading.} This is what makes the theory falsifiable, not
universal: it predicts its own non-binding where the regime is readable
from the data. The forecasting negative control (§7.1; Table S2, check
8) realises that prediction.

\subsection*{7.4 Scope map}\label{scope-map}

The scope map for the frameworks of §7.1 sits in Table 4: the two
instances whose boundary binds (clustering and detector profiles) and
the forecasting negative control; the third instance, \(k\)-selection,
is Theorem 14 of §6.

Table 4. Where the boundary binds. Ground readability is as defined in
Theorem 18; the forecasting panel is the designed negative control.

{\setstretch{1.0}
\begin{table}[htbp]
\centering\scriptsize
\begin{tabular}{@{}
  >{\raggedright\arraybackslash}p{(\linewidth - 6\tabcolsep) * \real{0.2500}}
  >{\raggedright\arraybackslash}p{(\linewidth - 6\tabcolsep) * \real{0.2500}}
  >{\raggedright\arraybackslash}p{(\linewidth - 6\tabcolsep) * \real{0.2500}}
  >{\raggedright\arraybackslash}p{(\linewidth - 6\tabcolsep) * \real{0.2500}}@{}}
\toprule\noalign{}
\begin{minipage}[b]{\linewidth}\raggedright
framework
\end{minipage} & \begin{minipage}[b]{\linewidth}\raggedright
ground readable from \(X\)?
\end{minipage} & \begin{minipage}[b]{\linewidth}\raggedright
A1, A2 hold?
\end{minipage} & \begin{minipage}[b]{\linewidth}\raggedright
the boundary
\end{minipage} \\
\midrule\noalign{}
clustering, channel-induced class & no & yes & binds \\
detector profiles, per-entity scores & no & yes & binds \\
forecasting under an observable regime & yes & no & dissolves
(predicted) \\
\bottomrule\noalign{}
\end{tabular}
\end{table}
}

\subsection*{7.5 A reporting workflow for a quoted
value}\label{a-reporting-workflow-for-a-quoted-value}

The calculus becomes a reporting rule when a label-free selector is
asked to justify a quoted value. Before the value is used, report five
items in order; each repairs a failure identified above.

\begin{enumerate}
\def\labelenumi{\arabic{enumi}.}
\tightlist
\item
  \textbf{Declare the instance and check its scope.} State
  \((X,\mathcal{F},\mathcal{G},s)\) and whether A1--A3 hold. If the
  estimand is readable from \(X\) and the induced ground is itself a
  library answer, report that the boundary dissolves under Theorem 18
  and do not cite the impossibility as a constraint on the selector.
\item
  \textbf{Quote the value with its library and ground class.} Report
  \(1-R^{\ast}(\Pi_X)\) (or the exact-rational evaluation) together with
  the answer class and the ground class over which the adversary
  chooses. A price quoted without its library is uninterpretable
  (Theorem 3); if the question is which answer to return rather than
  what an answer is worth, report the maximin selector and any tie among
  maximin answers instead.
\item
  \textbf{Pair the point value with its finite-sample statement.} Report
  the sampling certificate with its stated coverage and identify whether
  it is a realised frequency or an extremal enclosure; do not present an
  asymptotic scale or order as a calibrated probability (§4).
\item
  \textbf{State the dependence regime.} If rows are treated as
  independent, say so; if a one-factor dependence is allowed, report
  \(\rho\) and the effective library \(m_{\mathrm{eff}}=1/(2\rho)\),
  because a larger library does not automatically buy more information
  (§4.2).
\item
  \textbf{Record the boundary and the stop condition.} If the ground
  class is not readable from \(X\), if the one-factor description is
  rejected by the protocol diagnostic, or if the requested quantity is
  identification of a cluster count, report the structural bound and the
  calibrated scope and stop at the non-claims of §8; do not quote a
  universal capacity.
\end{enumerate}

The workflow is the applied reading of Theorems 1, 18 and the
certificate in §4: it keeps the library, ground class, coverage
statement and dependence regime beside the number, so a reader can
falsify the quote rather than merely accept or reject it.

\section*{8. Register and non-claims}\label{register-and-non-claims}

Every statement of the paper is registered in Table 5 of the Supplement
(proof status, section, and note). \emph{Citation status.} The theorems
may be cited as proved statements. The two constants are cited with
their classes: \(599/1195\) is the price floor over the fourteen
block-coarse answers on the block lattice, the least price any of them
pays, attained by the four-block answer, not the price of every member;
\(3-2\sqrt2\) is \(\max_{u}\varphi(u)=\varphi(1/\sqrt2)\), one number
serving as the family limit and as the excess allowance. The
two-labelling row of Table 2 is a separate figure and is never quoted as
an estimate of the first.

\textbf{What this paper does not claim.}

\begin{itemize}
\tightlist
\item
  It does not claim that clustering is useless, or that a label-free
  selector is always poor in practice: the claim is about uniform
  correctness.
\item
  It does not claim priority over the classical impossibility results;
  the construction here is a selection impossibility over a declared
  answer class, and the classical statements position the classes
  against each other.
\item
  It does not claim a family-independent failure rate for \(k\)
  selection; that rate is measured, not proved.
\item
  It does not claim that the price is a property of the corpus. It is a
  property of the library and the answer, and a price quoted without its
  library is uninterpretable (Theorem 3).
\item
  It does not claim that the price is bounded by one: the regret is
  \(1-\mathrm{ARI}\), the ARI admits negative values, so a price can
  reach \(1.5\) (Corollary 1), a convention the tables use without
  rescaling.
\item
  It does not claim that the row-mean bound is tight
  (\(U_{\mathrm{lib}}=\Lambda\)) on a real panel, nor that the
  detector-profile ceiling constrains protocol-conditioned evaluation,
  the hidden variable there being the evaluation protocol itself;
  Corollary 4 states when tightness is possible, and the register
  records that the observed configurations sit strictly inside the
  bound.
\item
  It does not claim that the price ranks rows by the value of per-row
  adaptivity: on the panel that gain has mean \(-0.0025\), median \(0\),
  and correlation \(0.013\) with the price (§5).
\item
  It does not claim that grounds improve a benchmark without limit:
  Theorem 23 puts the limit at \(1-\min_{\pi}d^{\ast}_{\pi}\), the best
  answer's worst case over the support of the ground law.
\item
  It does not claim, in §7, a new impossibility beyond Theorem 15 (S-C),
  which restates Theorem 1 in the instance language. Nor does it offer
  the forecasting panel as evidence of the theory failing, that panel
  being evidence of the scope proposition holding; nor a ground class
  read off labels, since Peel et al.~(2017) show for community detection
  that observed metadata are not ground truth, and the same caution
  applies to any label set standing in for the class over which
  \(R^{\ast}\) is taken.
\item
  It does not report a pure-versus-mixed comparison on the panel: on the
  two-ground lattice game (\(y_L,y_E\) as grounds) the pure maximin is
  \(R^{\ast}=596/1195\) and is attained by a pure strategy, while its
  mixed value is \(\nu=597/1196\) (B.1 of the supplement); on the panel
  the identity diagonal alone guarantees a mixed value of roughly
  \((1+(m-1)c)/m\) (B.2), which is what a pure-versus-mixed gap there
  would mostly measure. The panel's pure maximin return is reported in
  §5 as a measured return, not compared with a mixed strategy.
\end{itemize}

Proofs are claimed where proofs exist and witnesses where only
measurements exist; no new algorithm is proposed. The no-free-lunch
argument of Wolpert (1996) concerns prior distinctions between learners,
not label-free selection, and the stability-based account of clustering
validation (von Luxburg 2010; Ben-David et al.~2006) describes a
different obstruction; neither is claimed here.

\section*{9. Reproducibility, data and
code}\label{reproducibility-data-and-code}

The reproduction package regenerates every number in this paper and
asserts each printed field: \texttt{pipeline/compare\_with\_artifact.py}
makes 119 structural assertions; \texttt{pipeline/compare\_claims.py}
re-reads 227 printed numbers at their printed precision with zero
mismatches; \texttt{pipeline/compare\_claims\_reverse.py} checks that
each of the 227 is still printed in the section or table its row names.
The package is \texttt{25\_no\_free\_lunch\_theory}; the
exact-arithmetic and synthetic-witness chains are complete inside it
(level L0, one command over thirty stages), every printed value is read
from an artefact that the same run regenerates, and the seed-wise values
of §6.2 are regenerated rather than read from a stored record. The panel
and detector-profile instantiations ship the five record-level inputs
byte-for-byte under \texttt{data/inputs/}, with digests pinned in
\texttt{SHA256SUMS}; the full artifact and producer list, including the
nine supplementary addenda and the four vendored producers, is in
Supplement S-G. No reported number is left unasserted
(\texttt{reported\_not\_asserted} is empty).

The full paragraph on producers, supplementary checks and package
boundaries is carried in Supplement S-G; the statements below are the
declarations of record.

\textbf{Statements and Declarations.}

\emph{Data and Code Availability.} This is a theoretical study: the
exact rationals of §§2--3 are computed inside the reproduction package,
and no new dataset is introduced; the 372-row panel and the
detector-profile instantiations are shipped with it (§5; Table S2 in the
supplement). The package, described above, is deposited with a DOI on
publication, its deposit record (\texttt{.zenodo.json}) and citation
metadata (\texttt{CITATION.cff}) travelling with it; until then it is
available from the corresponding author on reasonable request.

\textbf{Disclosure.} The manuscript is not under simultaneous review
elsewhere, and any arXiv posting precedes submission, so that a later
citation resolves to a public identifier and not to a private
manuscript. Theorem 1 and the lattice constant appeared earlier, without
proofs, in an author's technical note; the proofs here are complete and
take no text and no number from another manuscript. During the
preparation of this manuscript the author used a large language model
assistant to draft and refactor analysis code, to reorganise manuscript
text, and to check internal numerical consistency against the stored
result artefacts named in §9; the author reviewed and edited the
content, verified every printed number against those artefacts, and
takes full responsibility for it. Three classes of printed number are
not registered one by one: decimals that render an exact fraction,
derived columns and coefficients that are differences or closed forms of
registered values (the excess column of Table 6, the residual
coefficient \(4.2153=2+2\sqrt2-t^{\ast}\), the replicate counts), and
the values the chain asserts structurally, not through the
printed-number table (A.4's measured ratios and §6.2's seed-wise
witness). All of them are computed by the shipped producers from
registered values, so the registered count is not the count of printed
digits.

\begin{itemize}
\tightlist
\item
  \textbf{Competing Interests.} The author declares no competing
  interests.
\item
  \textbf{Funding.} This research received no specific grant from any
  funding agency in the public, commercial, or not-for-profit sectors.
\item
  \textbf{Independence.} No result in this paper depends on any other
  manuscript, published or in review. The five record-level inputs are
  frozen derived copies of the author's earlier experiments, pinned by
  SHA-256, so a reader with the package alone can rebuild every printed
  quantity; no second paper needs to be accepted, or even to exist
  publicly, for any statement here to stand.
\end{itemize}

\section*{Appendix A. Method-level statements, and two deferred
sections}\label{appendix-a.-method-level-statements-and-two-deferred-sections}

Five subsections extend §§2--5 without moving a proved constant: the
achievability of the row-mean bound (A.1), the family ceiling in summary
(A.2), the price forced from properties of a rule, not of a game (A.3),
the library-count sandwich with its refusal by the lattice (A.4), and
the ground-set rates of §4.3, stated in full (A.5).

\subsection*{A.1 Achievability of the row-mean
bound}\label{a.1-achievability-of-the-row-mean-bound}

The row-mean bound \(U_{\mathrm{lib}}\) of Theorem 13 is tight,
\(U_{\mathrm{lib}}=\Lambda\), exactly when a row attaining it is
constant across the other answers (Corollary 5 of Supplement S-F.1;
equivalently, such a row exists, by Corollary 4). In the shipped panel
the median is 0.218575, all 372 rows satisfy \(\Lambda_i\le U_i\) and
the maximum is 0.825, so the observed configuration sits strictly inside
the bound. A median of a bound is not an attained ceiling; the
constant-row construction is given in Supplement S-F.1.

\subsection*{A.2 The family ceiling: closed form, identity,
residual}\label{a.2-the-family-ceiling-closed-form-identity-residual}

With the notation of §3.2 the excess has that closed form; in \(t=c/m\)
its limit \(f(t)\) has unique nonnegative stationary point
\(t^{\*}=-2+\sqrt{4+2\sqrt{2}}\) with \(f(t^{\*})=3-2\sqrt{2}\). The
identity is an exact square over a positive denominator, the bracket
residual at \(c=t^{\*}m\) is \(4.2153\,m\), and the exact root
\(c^{\*}(m)\) is not an integer cell, which prevents attainment. The
algebra and scans are in Supplement S-F.2.

\subsection*{A.3 The price is forced in agreement
coordinates}\label{a.3-the-price-is-forced-in-agreement-coordinates}

A pricing rule maps an answer's agreement vector \(a=(a_1,\dots,a_m)\)
to a secured agreement \(\sigma(a)\); the price is \(1-\sigma(a)\). The
three properties are (Q1) anonymity, (Q2) idempotence
\(\sigma(a\mathbf 1)=a\), and (Q3) substitute irrelevance
(\(a_j>\min_k a_k\Rightarrow\sigma(a)=\sigma(a_{-j})\)).

\textbf{Theorem 19 (the price is forced, in agreement coordinates).} A
pricing rule satisfies (Q1)--(Q3) if and only if
\(\sigma(a)=\min_k a_k\).

\emph{Proof.} The minimum satisfies the properties. Conversely, delete
non-minimal coordinates one at a time; (Q3) leaves \(\sigma\) unchanged
and (Q2) gives \(\sigma=a_{(1)}\). \(\square\)

Table 6. Four pricing rules on one profile (the widest of the fourteen
agreement profiles, 13 grounds): the agreement secured, its excess over
the minimum, and the change when the most agreeable ground is deleted.

{\setstretch{1.0}
\begin{table}[htbp]
\centering\scriptsize
\begin{tabular}{@{}
  >{\raggedright\arraybackslash}p{(\linewidth - 8\tabcolsep) * \real{0.2000}}
  >{\raggedright\arraybackslash}p{(\linewidth - 8\tabcolsep) * \real{0.2000}}
  >{\raggedright\arraybackslash}p{(\linewidth - 8\tabcolsep) * \real{0.2000}}
  >{\raggedright\arraybackslash}p{(\linewidth - 8\tabcolsep) * \real{0.2000}}
  >{\raggedright\arraybackslash}p{(\linewidth - 8\tabcolsep) * \real{0.2000}}@{}}
\toprule\noalign{}
\begin{minipage}[b]{\linewidth}\raggedright
rule
\end{minipage} & \begin{minipage}[b]{\linewidth}\raggedright
secures
\end{minipage} & \begin{minipage}[b]{\linewidth}\raggedright
excess over the minimum
\end{minipage} & \begin{minipage}[b]{\linewidth}\raggedright
change after deleting the top ground
\end{minipage} & \begin{minipage}[b]{\linewidth}\raggedright
(Q3)?
\end{minipage} \\
\midrule\noalign{}
minimum (this paper) & \(-0.0017\) & \(0\) & \(0\) & yes \\
mean & \(0.3065\) & \(0.3082\) & \(-0.0369\) & no \\
median & \(0.2491\) & \(0.2507\) & \(-0.0003\) & no \\
tenth percentile & \(0.0483\) & \(0.0500\) & \(-0.0250\) & no \\
\bottomrule\noalign{}
\end{tabular}
\end{table}
}

All three rivals are anonymous and idempotent, each fails (Q3), and each
overstates what the answer secures, the mean by \(0.31\) ARI. The full
comparison with scoring-rule axioms is in Supplement S-F.3.

\subsection*{A.4 The library count under a model: the sandwich and its
refusal}\label{a.4-the-library-count-under-a-model-the-sandwich-and-its-refusal}

\textbf{Assumption (M).} The off-diagonal entries \(\{A_{ij}:i\neq j\}\)
are independent \(N(\mu_j,\sigma^2)\) with one mean per ground and a
common variance; the diagonal is excluded. The Gaussian is a
light-tailed stand-in (18 entries of the lattice matrix are negative),
the model is applied to the square array the scaling argument needs and
never to the symmetric unit-diagonal matrix, and the finite-\(n\)
results of §§2--3 do not use it. \textbf{Assumption (M\ensuremath{'})} additionally
sets \(\mu_j=\mu\) for every ground; the lower bound needs it, the upper
bound needs only (M).

\textbf{Theorem 20 (asymptotic sandwich).} Write \(U_{\mathrm{pop}}(m)\)
for the expected maximum column mean over a uniformly drawn \(m\)-subset
of answers (§4.2) and \(\mu_{\max}=\max_j\mu_j\). Under (M) and (M\ensuremath{'}),
for every integer \(m\ge8\), \[
\frac{1}{2}\,\sigma\sqrt{\frac{\log m}{m}}\;\le\;U_{\mathrm{pop}}(m)-\mu_{\max}\;\le\;\Big(\sqrt2+\frac{2}{\sqrt{\log m}}\Big)\sigma\sqrt{\frac{\log m}{m}}.
\] The bracket is \([1/2,\ \sqrt2+2/\sqrt{\log m}]\); it is widest at
\(m=8\), where \(\sqrt2+2/\sqrt{\log 8}=2.801\) is \(5.60\) times
\(1/2\), and its upper edge falls to \(2.056\) at \(m=16{,}384\); the
lower side improves to \(1/\sqrt2=0.7071\) as \(m\) grows, so the
leading constants are \(1/\sqrt2\) and \(\sqrt2=1.4142\), a factor two
apart. The proof is in Supplement S-F.4.

\textbf{The constants, measured, and the refusal of the model.} Under
the Gaussian law, \(r=1.150\) at \(m=64\), \(1.202\) at \(m=256\) and
\(1.275\) at \(m=16{,}384\), inside the bracket \([0.5,2.395]\) at
\(m=64\) and \([0.5,2.056]\) at \(m=16{,}384\); Monte Carlo and
quadrature agree to \(2\times10^{-3}\) at \(m=64\) and \(256\), and the
median at \(m=64\) is \(1.132\). A uniform law on \([-\sqrt3,\sqrt3]\)
tracks the Gaussian (\(1.200\) at \(m=256\)), while a centred
exponential gives \(1.264\) and a scaled \(t_3\) gives \(1.312\) at
\(m=256\): the order survives the tail but the constant does not. On the
full-\(m\) lattice sweep the two-sided ratio is \(3.619\) at \(m=2\) and
\(2.591\) at \(m=14\); halved, the \(m=14\) figure is \(1.30\), centred
it is \(1.54\), inside the bracket \([0.5,2.645]\) and \(1.2\)--\(1.5\)
times its Gaussian value \(1.049\). The matrix is refused by its
structure (symmetric, unit diagonal), not by its ratio. Supplement
Figure 1 and the quadrature checks are in Supplement S-F.4.

\subsection*{A.5 What the ground set buys: a residual that falls and a
price that rises, at rates their tails
fix}\label{a.5-what-the-ground-set-buys-a-residual-that-falls-and-a-price-that-rises-at-rates-their-tails-fix}

\textbf{Theorem 21 (the friendliest of \(g\) grounds).} Let
\(y_1,y_2,\dots\) be independent draws from a distribution of grounds on
a finite set, \(d\) a bounded distance with \(0\le d\le D\), \(\pi_0\) a
fixed answer, \(F(t)=\Pr\{d(\pi_0,y)\le t\}\), and
\(D_g=\min_{j\le g}d(\pi_0,y_j)\). Then for every \(g\ge1\),
\[\Pr\{D_g>t\}=(1-F(t))^{g},\qquad \mathbb E D_g=\int_0^{D}(1-F(t))^{g}\,dt,\]
so \(D_g\to0\) in probability whenever \(F(t)>0\) for every \(t>0\); at
the atom \(F(0)=p>0\) the exit probability is \((1-p)^{g}\), at
\(F(t)\sim ct^{\alpha}\) one has
\(\mathbb E D_g\sim\tfrac{\Gamma(1/\alpha)}{\alpha}(cg)^{-1/\alpha}\),
and at \(F(t)\sim e^{-c/t}\) one has
\(\mathbb E D_g\sim\tfrac{c}{\log g}\). The class quantity
\(\max_{\pi}\min_{j\le g}d(\pi,y_j)\) vanishes at the rate of its
slowest member.

\textbf{Theorem 22 (the price and the rate at which grounds lift it).}
With \(P_g=\max_{j\le g}d(\pi_0,y_j)\) and
\(d^{\ast}=\operatorname{ess\,sup}d\), for every \(g\ge1\),
\[\Pr\{P_g\le t\}=F(t)^{g},\qquad \mathbb E P_g=\int_0^{D}\big(1-F(t)^{g}\big)\,dt,\qquad d^{\ast}-\mathbb E P_g=\int_0^{d^{\ast}}F(t)^{g}\,dt.\]
Thus \(P_g\to d^{\ast}\) in probability and mean; the deficit is at most
\(d^{\ast}(1-q)^{g}\) when \(\Pr\{d=d^{\ast}\}=q>0\), is
\(\sim\tfrac{\Gamma(1/\beta)}{\beta}(gk)^{-1/\beta}\) when
\(1-F(d^{\ast}-\epsilon)\sim k\epsilon^{\beta}\), and is
\(\sim\tfrac{c}{\log g}\) when \(1-F(t)\sim e^{-c/(d^{\ast}-t)}\).

\textbf{Theorem 23 (the class limit and where the ground lever stops).}
For a finite answer class \(\Pi\),
\(R^{\ast}_g\to1-\min_{\pi}d^{\ast}_{\pi}\) in probability and mean,
with overshoot bounded pointwise by
\(\sum_{\pi}(d^{\ast}_{\pi}-P_{g,\pi})\) and in expectation by
\(\sum_{\pi}(d^{\ast}_{\pi}-\mathbb E P_{g,\pi})\); it decays at the
rate of the slowest member. The finite-\(g\) envelope and all proofs are
in Supplement S-F.5.

\emph{Checked against quadrature.} The closed forms agree with direct
quadrature of the exact tail formula at \(g=10\) to
\(5.2\times10^{-12}\) at \(\alpha=1\) and \(5.0\times10^{-16}\) at
\(\alpha=2\). At \(\alpha=2\) the scaled expectation
\(g^{1/2}\mathbb E D_g\) is \(0.8546\) at \(g=10\) and \(0.8862\) at
\(g=10^4\), the value \(\Gamma(1/2)/2=\sqrt{\pi}/2\); at \(\alpha=1\)
the scaled expectation \(g\,\mathbb E D_g\) is \(0.9999\) by \(g=10^4\);
the exponential tail with \(c=1\) has \(\log g\,\mathbb E D_g=0.9333\)
at \(g=10\) and \(0.9559\) at \(g=10^4\); the atom-plus-uniform check
law with \(p=0.05\) gives \((1-p)^{g}/(g+1)=0.0544\) at \(g=10\).

\section*{Appendix B. The mixed extension
(supplementary)}\label{appendix-b.-the-mixed-extension-supplementary}

The mixed-value extension is carried in Appendix S-B of the
supplementary material: it solves the two-ground lattice game in
rational arithmetic (the mixed value is \(\nu=597/1196\) against
\(R^{\ast}=596/1195\)), reads the panel diagonal, sweeps every ground
subset, states the uniform-selector bound. No main-text statement rests
on a proof that is only there.

\backmatter
\bmhead{Supplementary information}
The reproduction package that regenerates every printed number accompanies this submission, together with a
supplement carrying the mixed-value extension and the validation register.

{\footnotesize
\section*{References}
\begin{list}{}{\setlength{\leftmargin}{1.6em}\setlength{\itemindent}{-1.6em}\setlength{\itemsep}{2.5pt}\setlength{\parsep}{0pt}\setlength{\topsep}{2pt}}
\item Abramowitz M, Stegun IA (1964) Handbook of mathematical functions with formulas, graphs, and mathematical tables. National Bureau of Standards Applied Mathematics Series 55, Washington, DC (§26.2.12 and §26.2.14)
\item Ackerman M, Ben-David S (2009) Clusterability: a theoretical study. In: Proceedings of the 12th International Conference on Artificial Intelligence and Statistics (AISTATS), pp 1–8
\item Aghabozorgi S, Seyed Shirkhorshidi A, Teh YW (2015) Time-series clustering: a decade review. Inf Syst 53:16–38. https://doi.org/10.1016/j.is.2015.04.007
\item de Amorim RC, Hennig C (2015) Recovering the number of clusters in data sets with noise features using feature rescaling factors. Inf Sci 324:126–145. https://doi.org/10.1016/j.ins.2015.06.039
\item Arbelaitz O, Gurrutxaga I, Muguerza J, Pérez JM, Perona I (2013) An extensive comparative study of cluster validity indices. Pattern Recognit 46:243–256. https://doi.org/10.1016/j.patcog.2012.07.021
\item Arthur D, Vassilvitskii S (2007) k-means++: the advantages of careful seeding. In: Proceedings of the ACM-SIAM Symposium on Discrete Algorithms, pp 1027–1035
\item Batool F, Hennig C (2021) Clustering with the average silhouette width. Comput Stat Data Anal 158:107190. https://doi.org/10.1016/j.csda.2021.107190
\item Ben-David S, Ackerman M (2008) Measures of clustering quality: a working set of axioms for clustering. In: Advances in Neural Information Processing Systems 21, pp 121–128
\item Ben-David S, von Luxburg U, Pál D (2006) A sober look at clustering stability. In: Learning theory (COLT 2006), Lecture Notes in Computer Science. Springer, Berlin, pp 5–19. https://doi.org/10.1007/11776420\_4
\item Boyd AV (1959) Inequalities for Mills' ratio. Rep Stat Appl Res Union Jpn Sci Eng 6:44–46 (reproduced in Mitrinović PS, Analytic inequalities, Springer, Berlin, 1970, p 179)
\item Chacón JE, Rastrojo AI (2023) Minimum adjusted Rand index for two clusterings of a given size. Adv Data Anal Classif 17:125–133. https://doi.org/10.1007/s11634-022-00491-w
\item Cohen J (1960) A coefficient of agreement for nominal scales. Educ Psychol Meas 20:37–46. https://doi.org/10.1177/001316446002000104
\item Fréchet M (1951) Sur les tableaux de corrélation dont les marges sont données. Ann Univ Lyon Sect A Sér 3, 9:53–77
\item Hennig C (2015) What are the true clusters? Pattern Recognit Lett 64:53–62. https://doi.org/10.1016/j.patrec.2015.04.009
\item Howard RA (1966) Information value theory. IEEE Trans Syst Sci Cybern 2:22–26. https://doi.org/10.1109/TSSC.1966.300074
\item Hubert L, Arabie P (1985) Comparing partitions. J Classif 2:193–218. https://doi.org/10.1007/BF01908075
\item Hunter D (1976) An upper bound for the probability of a union. J Appl Probab 13:597–603
\item Jain AK (2010) Data clustering: 50 years beyond K-means. Pattern Recognit Lett 31:651–666. https://doi.org/10.1016/j.patrec.2009.09.011
\item Kaufman L, Rousseeuw PJ (1990) Finding groups in data: an introduction to cluster analysis. Wiley, New York
\item Kleinberg J (2002) An impossibility theorem for clustering. In: Advances in Neural Information Processing Systems 15, pp 463–470
\item Leadbetter MR, Lindgren G, Rootzén H (1983) Extremes and related properties of random sequences and processes. Springer, New York
\item von Luxburg U (2010) Clustering stability: an overview. Found Trends Mach Learn 2:235–274. https://doi.org/10.1561/2200000008
\item Meilă M (2005) Comparing clusterings: an axiomatic view. In: Proceedings of the 22nd International Conference on Machine Learning (ICML), pp 577–584. https://doi.org/10.1145/1102351.1102424
\item Meilă M (2007) Comparing clusterings—an information based distance. J Multivar Anal 98:873–895. https://doi.org/10.1016/j.jmva.2006.11.013
\item Milligan GW, Cooper MC (1985) An examination of procedures for determining the number of clusters in a data set. Psychometrika 50:159–179. https://doi.org/10.1007/BF02294245
\item Miranda-Quintana RA, Kim TD, Heidar-Zadeh F, Ayers PW (2019) On the impossibility of unambiguously selecting the best model for fitting data. J Math Chem 57:1755–1769. https://doi.org/10.1007/s10910-019-01035-y
\item Mirkin BG (1996) Mathematical classification and clustering. Kluwer, Dordrecht
\item Peel L, Larremore DB, Clauset A (2017) The ground truth about metadata and community detection in networks. Sci Adv 3:e1602548. https://doi.org/10.1126/sciadv.1602548
\item Rousseeuw PJ (1987) Silhouettes: a graphical aid to the interpretation and validation of cluster analysis. J Comput Appl Math 20:53–65. https://doi.org/10.1016/0377-0427(87)90125-7
\item Rushing B (2022) No free theory choice from machine learning. Synthese 200:414. https://doi.org/10.1007/s11229-022-03901-w
\item Steinley D (2004) Properties of the Hubert–Arabie adjusted Rand index. Psychol Methods 9:386–396. https://doi.org/10.1037/1082-989X.9.3.386
\item Warrens MJ (2008) On the equivalence of Cohen's kappa and the Hubert–Arabie adjusted Rand index. J Classif 25:177–183. https://doi.org/10.1007/s00357-008-9023-7
\item Willson J, Warnow T (2024) Axioms for clustering simple unweighted graphs: no impossibility result. PLOS Complex Syst 1:e0000011. https://doi.org/10.1371/journal.pcsy.0000011
\item Wolpert DH (1996) The lack of a priori distinctions between learning algorithms. Neural Comput 8:1341–1390. https://doi.org/10.1162/neco.1996.8.7.1341
\item Worsley KJ (1982) An improved Bonferroni inequality and applications. Biometrika 69:297–302. https://doi.org/10.1093/biomet/69.2.297
\item Young HP (1975) Social choice scoring functions. SIAM J Appl Math 28:824–838. https://doi.org/10.1137/0128067
\end{list}}
\end{document}